\pdfoutput=1

\documentclass{article}

\usepackage{microtype}
\usepackage{graphicx}
\usepackage{subfigure}
\usepackage{booktabs}
\usepackage{amsmath}
\usepackage{amssymb}
\usepackage{listings}

\usepackage{hyperref}

\usepackage[accepted]{mlsys2025}
\makeatletter\renewcommand{\Notice@String}{}\makeatother
\hypersetup{pdftitle={Harness/Model Co-Design at the Architectural Level via Programmable Latent Context}, pdfauthor={Amadou Latyr Ngom, Tim Kraska}}
\usepackage{array}
\newcolumntype{L}[1]{>{\raggedright\arraybackslash}p{#1}}
\newcommand{\hptable}[3]{%
  \begin{table}[!ht]
  \caption{#1}\label{#2}
  \vspace{2pt}
  \small
  \begin{tabular}{@{}L{0.2\textwidth}L{0.77\textwidth}@{}}
  \toprule
  #3
  \bottomrule
  \end{tabular}
  \end{table}}
\definecolor{acOurs}{rgb}{0.843,0.188,0.122}       %
\definecolor{acKey}{gray}{0.42}
\definecolor{acComment}{gray}{0.59}
\definecolor{acCodeBg}{gray}{0.969}
\definecolor{acRule}{gray}{0.8}
\lstdefinelanguage{acjson}{morecomment=[l]{//}, sensitive=true,
  emph=[1]{role,content,type,text,tool_calls,name,arguments}, emphstyle=[1]{\color{acKey}},
  emph=[2]{activation_context,encoder,input}, emphstyle=[2]{\color{acOurs}\bfseries}}
\lstdefinelanguage{acpy}[]{Python}{morecomment=[l]{\#}, keywordstyle=\bfseries,
  deletekeywords={None}, keywordstyle=[2]{},   %
  emph={declare_encoder,register_ac,encode,ACWrite,ACEncoder}, emphstyle={\color{acOurs}\bfseries}}
\usepackage[nameinlink,capitalise,noabbrev]{cleveref}
\crefname{lstlisting}{Listing}{Listings}

\newif\ifshowauthornotes
\showauthornotesfalse

\definecolor{todoDarkRed}{rgb}{0.55,0.00,0.00}
\definecolor{amadouDarkGreen}{rgb}{0.00,0.40,0.20}

\ifshowauthornotes
\newcommand{\todo}[1]{%
  \textcolor{todoDarkRed}{\textbf{TODO:} #1}}
\newcommand{\Amadou}[1]{%
  \textcolor{amadouDarkGreen}{\textbf{Amadou:} #1}}
\else
\newcommand{\todo}[1]{}
\newcommand{\Amadou}[1]{}
\fi

\mlsystitlerunning{Harness/Model Co-Design at the Architectural Level via Programmable Latent Context}

\begin{document}

\twocolumn[
\mlsystitle{Harness/Model Co-Design at the Architectural Level via Programmable Latent Context}

\begin{mlsysauthorlist}
\mlsysauthor{Amadou Latyr Ngom}{mit}
\mlsysauthor{Tim Kraska}{mit}
\end{mlsysauthorlist}

\mlsysaffiliation{mit}{MIT CSAIL, Cambridge, MA, USA}
\mlsyscorrespondingauthor{Amadou Latyr Ngom}{ngom@mit.edu}
\mlsyscorrespondingauthor{Tim Kraska}{kraska@mit.edu}

\mlsyskeywords{Activation contexts, AI agents, machine learning systems}

\vskip 0.3in

\begin{abstract}
Agent harnesses communicate with models via text or audiovisual token channels. Current harness/model co-design, largely an extension of post-training, leaves this channel fixed, forcing the harness to flatten all values into native tokens and truncate information at critical points: long trajectories are compacted into summaries, subagents return only their final answers, and retrieval shows only a few candidates. We propose an alternative form of co-design at the architectural level. The harness dynamically programs specialized sub-models that turn arbitrary information into \textit{Activation Contexts}: latent values written into the model as input-layer embeddings, hidden-layer residuals or directly ingested key-value (KV) pairs. Previously elided or summarized information can then be efficiently made visible to the model without overflowing its context window. We evaluate Activation Contexts on four workloads to show their ability to preserve information with fewer tokens. In all four, the model itself stays frozen; only its inputs are trained. In retrieval question answering, it matches or exceeds text accuracy with 9--19$\times$ fewer tokens. In corpus compression on LongHealth, it matches the 79.5\% accuracy of the full text corpus with 10$\times$ fewer tokens, and reaches 81.5\% with further training. At the same size, Cartridges reaches 69\% despite using $\sim$100$\times$ more training tokens. When resuming compacted agent trajectories, it preserves the information of the full context, even needing fewer continuation tokens on the hardest tasks, while compacting 5.6$\times$ faster than text summarization. In multi-agent synthesis, it lets an agent read its subagents' trajectories, picking a correct run on 86.6\% of DeepMath-103K problems where only some subagents are right, versus 76.5--77.2\% for text-based synthesis.
\end{abstract}
]

\printAffiliationsAndNotice{}

\section{Introduction}
\begin{figure*}[t]
  \centering
  \includegraphics[width=1\linewidth]{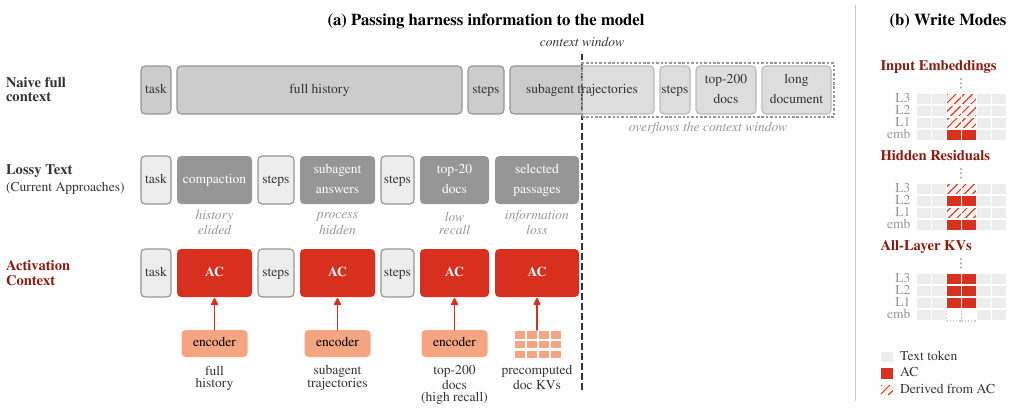}
  \vspace{-1em}
  \caption{Overview of Activation Context. (a) The same agent trajectory passed to the model as full text, as lossy text, and as Activation Context. (b) The three write modes. Input Embeddings replace token embeddings, and every layer above is derived from them; Hidden Residuals additionally write to selected layers; All-Layer KVs write keys and values into every layer's cache, without a forward pass.}
  \label{fig:overview}
\end{figure*}
Improvements in agent capabilities are driven in part by model improvements and in part by harness improvements (a harness being the code that orchestrates LLM calls, executes generated commands and provides context). Beyond general purpose improvements, which tend to be costly, domain-specific specialization more reliably and cheaply leads to quality and efficiency gains. While harnesses \cite{hu2024automateddesignagenticsystems, zhang2024aflowautomatingagenticworkflow, zhang2025darwingodelmachineopenended, lee2026metaharnessendtoendoptimizationmodel, ngom2026tressoirunifyingonlineoffline} and models \cite{chen2023fireacttowardlanguageagent, pan2025trainingsoftwareengineeringagents, jin2025searchr1trainingllmsreason} have generally been specialized in isolation, recent work on harness/model co-design has shown stronger benefits from joint specialization \cite{kim2026whalesimplerecipejoint, soylu2024finetuningpromptoptimizationtwo, bo2026promptparametercooptimizationlarge}.

However, the harness can only communicate with the model through textual and, for some models, multimodal tokens. All the information a harness manages must be flattened into these tokens, and whatever does not fit in the context window is summarized or dropped. This information loss is most visible in long-horizon, multi-agent harnesses such as those used for coding and deep research. Compaction replaces a long trajectory with a short text summary, forcing the agent to rederive or lose what the summary left out. Subagents return only their final answers to the main agent without the internal process behind them. Retrieval can only show a limited number of candidates for cost and context reasons. Domain-specific corpora that are reused across many queries must either occupy the context window in full and cost a prefill operation every time they are used, or be cut down to selected passages, losing information.

Current co-design does not address this bottleneck. It is largely an extension of post-training \cite{kim2026whalesimplerecipejoint}: it generates trajectories with the given harness (or synthesizes them with an oracle agent), then reinforces the correct ones to better align the model with the harness \cite{zelikman2022starbootstrappingreasoningreasoning, gulcehre2023reinforcedselftrainingrestlanguage, yang2025swesmithscalingdatasoftware}. This approach has the benefit of simplicity and generality, in that it applies out-of-the-box to any harness and domain. However, since the communication channel between the harness and model remains unchanged, the limitations above remain fundamentally unaddressed.

\textbf{Our Approach.} Our key inspiration is multimodal models \cite{li2023blip2bootstrappinglanguageimagepretraining, liu2023visualinstructiontuning, bai2025qwen3vltechnicalreport, xu2025qwen25omnitechnicalreport}, where a side model tailored to an input modality (e.g., vision transformers \cite{dosovitskiy2020imageworth16x16words} for images, audio encoders \cite{radford2022robustspeechrecognitionlargescale, chu2024qwen2audiotechnicalreport} for audio) attaches vector embeddings to the main model's input stream. These embeddings effectively form a dense, continuous ``vocabulary'' that is better adapted to the modality than text tokens. We argue that the harness's own data, such as trajectories, subagent outputs and retrieved documents, should be treated the same way and have encoders of their own. Moreover, while current multimodal approaches mostly write to the input stream, nothing prevents writing to internal activations or KVs for more representational power \cite{li2021prefixtuningoptimizingcontinuousprompts, eyuboglu2025cartridgeslightweightgeneralpurposelong, zweiger2026fastkvcompactionattention}, which we find substantially increases the information conveyed.

In our view, the harness/model interface should be enriched to allow the harness to declare arbitrary data types, map them to specific sub-models and determine how they plug into the main model as latent values. We call these latent values Activation Context (AC), and the sub-models that produce them AC encoders. A harness places ACs in its trajectory the same way it places images today, and chooses one of three write modes (\cref{fig:overview}b): Input Embeddings replace token embeddings, Hidden Residuals additionally write to the hidden states of selected layers, and All-Layer KVs are ingested directly into every layer's KV cache. An AC encoder can compute ACs online, as for a compacted trajectory or retrieved documents. ACs can also be trained offline in advance without an encoder (encoder-free ACs) and plugged in on demand, as for a document reused across queries (\cref{fig:overview}a). To keep the KV cache correct, writes only apply to the ongoing turn and are subsequently cached. The interface is inspired by the completions API and is compatible with existing harnesses. We support Input Embeddings and Hidden Residuals through vLLM \cite{kwon2023efficientmemorymanagementlarge}, and All-Layer KVs through a custom engine.

With well-trained encoders, ACs can reduce, and in some cases eliminate, the information loss described above. We train AC encoders while generally keeping the main model frozen, though we also support a joint LoRA adapter on the main model. Our recommended training recipe starts from a general reconstruction phase before task-specific training. For encoder-free ACs, we instead treat the written values themselves as trainable parameters, starting from a closed-form fit \cite{zweiger2026fastkvcompactionattention} and refining them with gradient descent. We find that both the reconstruction phase and the choice of write mode matter, and that with enough training data, the encoder alone suffices without adapting the main model. We show ablations in \cref{sec:trainingablationsexpt}.

\textbf{Relation to prior work.} Several lines of work can be seen as special cases of Activation Context. Multimodal models, encoders for structured data such as graphs, tables, 3D scenes and molecules \cite{perozzi2024letyourgraphdo, su2024tablegpt2largemultimodal, xu2024pointllmempoweringlarge, liu2023molcamoleculargraph}, and context compressors such as ICAE and xRAG \cite{ge2024incontextautoencodercontextcompression, cheng2024xragextremecontextcompression} write encoder-produced embeddings. Prefix-Tuning, Cartridges and Attention Matching \cite{li2021prefixtuningoptimizingcontinuousprompts, eyuboglu2025cartridgeslightweightgeneralpurposelong, zweiger2026fastkvcompactionattention} fit all-layer KVs offline for a fixed task or document, and gist tokens \cite{mu2023learningcompresspromptsgist} predict them from a prompt. Recent latent multi-agent methods \cite{fu2026cachetocachedirectsemanticcommunication, zou2026latentcollaborationmultiagentsystems} pass hidden states or KVs between models. To our knowledge, none of these works frames the problem as general harness/model co-design meant to handle the variety of events a harness has to deal with. Activation Context can put them behind a programmable and general-purpose interface usable by any harness seamlessly (including existing ones) and trainable for any domain, enabling a greater degree of flexibility and specialization.

\textbf{Results.} We evaluate ACs on four workloads that correspond to the information losses above. In all of them, the main model stays frozen; only its inputs are trained. In retrieval question answering on HotpotQA, ACs over the top 100 BM25 results reach 58.0\% accuracy versus 54.4\% for the same results as text, using 1.3k instead of 12.1k tokens, and match text over the top 200 with about 19$\times$ fewer tokens. In corpus compression on LongHealth, ACs match the 79.5\% accuracy of the full 60k-token context after 0.5M training tokens and reach 81.5\% after 1M, while Attention Matching reaches 75.3\%, and Cartridges 69\% after 100M training tokens. When resuming compacted agent trajectories from Long Code Arena, ACs at 10$\times$ compression solve as many tasks as the full context (69.5\% vs 69.0\%); on the hardest quarter of tasks, they need 27.7k continuation tokens, fewer than the full context (28.9k) and a text summary (33.4k), and they are 5.6$\times$ faster to compute than the summary. In multi-agent synthesis on DeepMath-103K, a synthesizer that reads its subagents' trajectories as ACs picks a correct run on 86.6\% of the problems where only some subagents are right, versus 76.5--77.2\% for textual synthesis.

\textbf{Our Contributions:}
\begin{itemize}
    \item A richer interface for harness/model co-design at the architectural level. The harness declares AC encoders or encoder-free ACs and writes them into the model in three modes, while keeping the KV cache correct and staying compatible with the completions API.
    \item A study of how to train ACs for task specialization, covering the role of a reconstruction phase before task-specific training, the choice of write mode, and whether the main model needs to be adapted.
    \item An evaluation on four agentic workloads, each tied to a source of information loss in current harnesses, where ACs improve accuracy, token efficiency, or both.
\end{itemize}

\section{Activation Context}
\label{sec:approach}
This section describes the Activation Context interface, its three write modes, the training of AC encoders, and how the inference engine serves ACs.

\begin{figure*}[t]
\centering
\includegraphics[width=\linewidth]{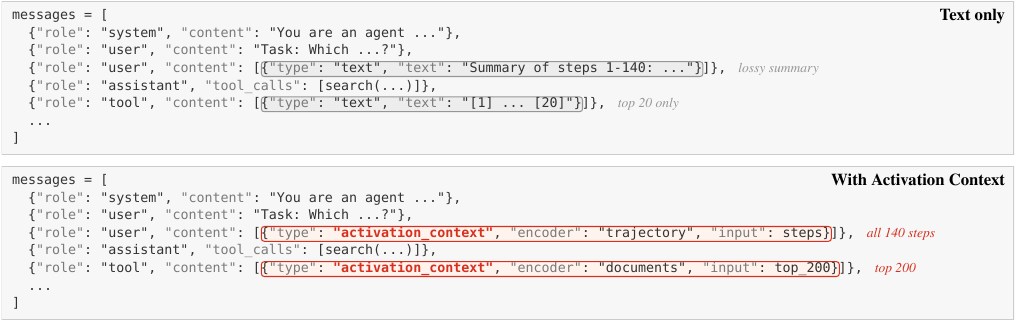}
\vspace{-1.5em}
\caption{The same agent trajectory in the standard (top) and updated (bottom) completions interface.}
\label{fig:messages}
\end{figure*}

\subsection{Background: the Completions Interface}
\label{sec:background}
A harness communicates with a model through the completions interface (\cref{fig:messages}, top). Each call sends a trajectory: a list of messages with roles (system, user, assistant, tool), whose content is a list of typed parts such as text or images. The model replies with the next assistant message, which may contain tool calls; the harness executes them and appends their results as tool messages before the next call. An inference engine sits between the two. It renders the messages into tokens with the chat template, maps text tokens to embeddings and image or audio parts to vectors from a modality encoder, and runs the model.

Harnesses build their behaviors on top of this interface. Compaction appends a request for a summary and replaces the trajectory with the resulting text. A subagent is a new or forked trajectory whose last assistant message is placed in the parent trajectory. Retrieval places selected documents in a tool or user message. In all three cases, the information reaches the model as text tokens.

\subsection{Activation Context Interface}
\label{sec:interface}
As shown in \Cref{fig:messages} (bottom), we add a new content part type to the completions interface, \texttt{activation\_context}, which names an AC encoder and gives it an input. The input is any value the encoder can read, such as a list of messages, a set of documents or a subagent's trajectory. A part can also name an encoder-free AC instead, trained in advance, for example for a document reused across tasks. We call the model that receives ACs the reader. It is the model the harness already calls, optionally tuned with a LoRA adapter \cite{hu2022lora} (\cref{sec:training}). An AC takes $m$ rows of the reader's sequence, where $m = \lceil r n \rceil$ for an input of $n$ tokens and a compression ratio $r$.

\begin{figure}[t]
\begin{lstlisting}[language=acpy, caption={Engine interface. The harness declares AC encoders and encoder-free ACs once, by name; every encoder returns one \texttt{ACWrite} for its part's $m$ rows.}, label={lst:engine}, captionpos=b]
class Engine:
    # Load the reader (the harness's model).
    def __init__(self, reader, adapter): ...
    # Declare an AC encoder once, by name.
    def declare_encoder(self, name, encoder): ...
    # Register an encoder-free AC once, by name.
    def register_ac(self, name, values: ACWrite): ...
    # Completions API; messages hold AC parts.
    def complete(self, messages) -> Message: ...

class ACEncoder(Protocol):
    # One of the three write modes.
    write_mode: str
    # Default compression ratio r.
    ratio: float
    def encode(self, input, ratio) -> ACWrite: ...

class ACWrite:
    # [m, d]: Input Embeddings, Hidden Residuals
    embeds: Tensor | None
    # layer -> [m, d]: Hidden Residuals
    residuals: dict[int, Tensor]
    # layer -> (A_K, A_V) [m, d_kv]: All-Layer KVs
    kvs: dict[int, tuple[Tensor, Tensor]]
\end{lstlisting}
\vspace{-1.5em}
\end{figure}
AC encoders and encoder-free ACs are declared once on the engine (\cref{lst:engine}), each with its weights, its write mode and a default compression ratio that a part can override. Per call, an encoder returns an \texttt{ACWrite} holding the values written for the part's $m$ rows, which depend on the write mode.

\subsection{Writing Activation Contexts}
\label{sec:writemodes}
Let the reader have $L$ layers, and let $h^\ell$ be the hidden states entering layer $\ell$, so that $h^1$ holds the input embeddings. Each layer $\ell$ computes keys $K^\ell$ and values $V^\ell$ from $h^\ell$, which the KV cache keeps for later positions and turns. We write $h^\ell_{\mathrm{ac}}$, $K^\ell_{\mathrm{ac}}$ and $V^\ell_{\mathrm{ac}}$ for their $m$ rows at an AC position. An encoder maps the part's input $c$ to a write $A = f_\phi(c)$, and the three write modes differ in which of these $A$ sets (\cref{fig:overview}b):
\begin{align}
\text{Input Embeddings:}\quad & h^1_{\mathrm{ac}} = A^1, \label{eq:input}\\
\text{Hidden Residuals:}\quad & h^1_{\mathrm{ac}} = A^1,\ \ h^\ell_{\mathrm{ac}} \mathrel{+}= A^\ell, \label{eq:residual}\\
\text{All-Layer KVs:}\quad & (K^\ell_{\mathrm{ac}}, V^\ell_{\mathrm{ac}}) = (A^\ell_K, A^\ell_V)\ (\text{all } \ell). \label{eq:kv}
\end{align}
Hidden Residuals add $A^\ell$ only at a few selected layers $\ell$, and All-Layer KVs write every layer. In the first two modes, the reader prefills the $m$ rows as it does text tokens, so their keys and values are computed by the reader from $A$ and the preceding context. In All-Layer KVs, the encoder produces the keys and values of every layer directly, and the reader skips the prefill of the rows. Since later positions read the rows only through attention, that is, through $K^\ell_{\mathrm{ac}}$ and $V^\ell_{\mathrm{ac}}$, any write of the first two modes induces keys and values that an All-Layer KV write could set directly; Input Embeddings are in turn Hidden Residuals with no selected layers. This expressiveness comes with two constraints. The encoder must produce keys and values in the shape of every reader layer, for example with a head per reader layer, or as a copy of the reader with a different LoRA adapter (ours). Further, the reader must be a pure attention model: hybrid readers such as Qwen3.5 also carry the rows through recurrent layers, whose states KVs cannot set. KVs can also have a different number of rows in each layer (non-uniform KVs), as in our corpus compression experiment; $m$ is then the average over layers. Non-uniform KVs give a better representation, at the cost of more complexity and a harder integration with inference engines, whose caches assume the same number of positions in every layer. They also require an additional per-entry attention bias (not shown in \texttt{ACWrite}). \Cref{tab:writemodes} summarizes the modes.

\begin{table}[t]
\caption{Write modes, for an AC part of $m$ rows. In all three, the part takes $m$ entries per layer in the KV cache, the same as $m$ text tokens.}
\label{tab:writemodes}
\centering
\footnotesize
\setlength{\tabcolsep}{3pt}
\begin{tabular}{@{}lccc@{}}
\toprule
 & Input & Hidden & All-Layer \\
 & Embeddings & Residuals & KVs \\
\midrule
Writes & $h^1$ & $h^1$, selected $h^\ell$ & all $K^\ell, V^\ell$ \\
Reader prefill & yes & yes & no \\
Values per row & $d$ & $d$ per written layer & $2 d_{kv}$ per layer \\
\bottomrule
\end{tabular}
\end{table}

\subsection{AC Encoders and Training}
\label{sec:training}
In our experiments, an AC encoder is a pretrained language model with a LoRA adapter that reads the input followed by or interspersed with $m$ summary positions. Small heads map its final states at those positions into the reader's input space ($A^1$) and, for Hidden Residuals, into each $A^\ell$. The residual heads start at zero, so a new Hidden Residuals encoder initially behaves like an Input Embeddings one. For All-Layer KVs, the encoder is a copy of the reader with a different LoRA adapter, and the keys and values its layers compute at the summary positions become $(A^\ell_K, A^\ell_V)$. The reader can optionally carry its own LoRA adapter to better interpret the written vectors.

\textbf{Notation.} For simplicity, we consider a training example with a text context $x$, one AC input $c$ and a target $y$. Real training items are trajectories that interleave several text spans, AC parts and target spans. The equations below generalize to them directly, but writing them out would complicate the notation. We also omit the conditioning on $y_{<t}$. We write $x \oplus f_\phi(c)$ for the reader's input with the AC part, where the encoder $f_\phi$ turns $c$ into the write $A$, and $x \oplus c_{\mathrm{ref}}$ for the same context with a reference text $c_{\mathrm{ref}}$ in place of the part. The reference can be $c$ itself, or a better one, such as only the gold documents among the retrieved results. A better reference can teach the encoder to produce writes equivalent to an ideal context. $p_\psi$ is the reader's next-token distribution with its optional LoRA adapter $\psi$, and $p_0$ the reader without adapter. The encoder parameters $\phi$ and the optional adapter $\psi$ are trained jointly.

\textbf{Supervised fine-tuning.} The default objective is the cross-entropy of the target:
\begin{equation}
\mathcal{L}_{\mathrm{SFT}} = -\sum_{t} \log p_\psi\big(y_t \mid x \oplus f_\phi(c)\big).
\label{eq:sft}
\end{equation}
The target $y$ can be a gold answer, the input itself for reconstruction, or a sample from a teacher, such as the reader given $x \oplus c_{\mathrm{ref}}$ or a larger model, kept only when a reward accepts it. \Cref{eq:sft} then becomes rejection-sampling fine-tuning \cite{dong2023raftrewardrankedfinetuning, yuan2023scalingrelationshiplearningmathematical}. Iterative reinforcement learning (RL) methods such as GRPO \cite{shao2024deepseekmath} are also supported but orthogonal to this work.

\textbf{Distillation.} The reader can instead match, at every target position, its own distribution given the reference:
\begin{equation}
\mathcal{L}_{\mathrm{KL}} = \sum_{t} \mathrm{KL}\big(p_0(\cdot \mid x \oplus c_{\mathrm{ref}}) \,\big\|\, p_\psi(\cdot \mid x \oplus f_\phi(c))\big),
\label{eq:kl}
\end{equation}
so that reading the AC behaves like reading the reference. We store the teacher's top-$k$ log-probabilities and the remaining mass per position, and compute \cref{eq:kl} over these $k{+}1$ outcomes.

\textbf{No-context penalty.} Since a reader adapter changes the reader for every call, including calls without ACs, we add a penalty that keeps the reader unchanged on the text context alone to avoid general degradation:
\begin{equation}
\mathcal{R} = \sum_{t} \mathrm{KL}\big(p_0(\cdot \mid x) \,\big\|\, p_\psi(\cdot \mid x)\big).
\label{eq:penalty}
\end{equation}
The total loss is $\mathcal{L} + \lambda \mathcal{R}$, with $\mathcal{R}$ computed on a random fraction $\rho$ of each batch and scaled by $1/\rho$.

\textbf{Encoder-free ACs.} For an encoder-free AC, the written values $A$ are themselves the trainable parameters. We initialize them with the closed-form Attention Matching fit $A_0$ \cite{zweiger2026fastkvcompactionattention} and train them with the same objectives, with $A$ in place of $f_\phi(c)$.

\textbf{Phases.} Encoder training has two phases. A reconstruction phase on general text uses \cref{eq:sft} with $y = c$, so the reader learns to recover the input from its AC. A task phase then uses the harness's own data, with $y$ an answer or a continuation of the trajectory. \Cref{sec:trainingablationsexpt} studies both phases and the write modes.

\subsection{Engine Implementation}
\label{sec:engine}
\textbf{Overview.} The engine serves the reader and the AC encoders together. For each request, it encodes the AC parts of new messages, applies each part's \texttt{ACWrite} (\cref{lst:engine}) during prefill according to \cref{eq:input,eq:residual,eq:kv}, and then decodes as usual. To support RL, its training code exchanges the updated weights with its inference code so that rollouts can use the latest ACs. Each exchange gives an encoder a new version, which invalidates its cached outputs.

\textbf{KV cache correctness.} An AC part is encoded when its message is first submitted, and its writes are applied during its initial prefill. Afterwards, the KV cache at the part's positions holds entries that reflect these writes. Later turns reuse it as they reuse the cache of text tokens. Writes never apply to positions that are already in the cache, since that would invalidate every position after them. A harness that wants to change an AC (for example to re-compact a longer history) places a new part as it would with new text, and truncates the old trajectory.

\textbf{Efficiency.} An AC part replaces $n$ text tokens with $m$ rows, with $m$ generally being an order of magnitude smaller. ACs can still cost one encoder call, but the encoder is decode-free and can be smaller than the reader. Concurrent calls are batched, and their outputs are cached by input and encoder version, so an AC that appears in many requests is encoded once. An encoder-free AC skips the call. On the reader side, Input Embeddings and Hidden Residuals, unlike All-Layer KVs, still require a prefill at $m$ positions. We perform an efficiency study in \cref{sec:trainingablationsexpt}.

\textbf{Serving.} vLLM \cite{kwon2023efficientmemorymanagementlarge} accepts input embeddings in place of tokens, which suffices for Input Embeddings. We extended it to support Hidden Residuals through a plugin: each AC row carries its per-layer residuals $A^\ell$, which are added to the reader's hidden states. Our custom engine supports All-Layer KVs, which directly place $(A^\ell_K, A^\ell_V)$ in the cache.

\section{Evaluation}
\label{sec:evaluation}

We now evaluate ACs. \cref{sec:retrievalexpt,sec:corpuscompressionexpt,sec:trajcompactionexpt,sec:multiagentexpt} cover real-world workloads that harnesses must handle: Retrieval Q/A, Corpus Compression, Agent Trajectory Compaction, and Multi-Agent Result Synthesis. \cref{sec:trainingablationsexpt} gives training, efficiency and ablation insights, and the appendix lists hyperparameters.

\textbf{Hardware.} Experiments run on a heterogeneous GPU pool (NVIDIA H200, GH200, and RTX PRO 6000) drawn from our institution's clusters and AWS, with jobs placed according to availability. Only timing comparisons are made on a single GPU type, so speed differences reflect the method irrespective of hardware.

\subsection{Retrieval Q/A}
\label{sec:retrievalexpt}

\textbf{Overview.}
Retrieval systems must restrict the number of results returned to a model for context limit or efficiency reasons, which necessarily affects the quality of generated answers. In this section, we show how ACs allow returning more results with fewer tokens and achieve greater accuracy.

\textbf{Datasets and Benchmarks.}
We evaluate on HotpotQA \cite{yang2018hotpotqadatasetdiverseexplainable}. Our test set is 1,000 questions sampled at random from its validation split (799 bridge, 201 comparison). Our disjoint dev set is 1,000 questions. Our training questions are drawn from the train split. We collect every paragraph into one retrieval corpus of 509,315 passages. All experimental arms use a single-hop retrieval from the question, allowing us to have uniform visible context (multi-hop retrieval would introduce more confounding variations across arms). We refer to \cref{sec:trajcompactionexpt} for ACs operating with multi-step agents. We report greedy accuracy.

\textbf{Comparisons.} The baseline is a Qwen3.5-9B given the top-k (with varying k) BM25 \cite{robertson2009bm25} retrieval results, with thinking disabled for all arms. Our method passes the top-k results through a tuned Qwen3.5-2B encoder, which turns them into ACs with $10\times$ fewer tokens. The 9B reader stays frozen (same as baselines). The training procedure follows the one described in \cref{sec:approach}: general reconstruction first, followed by question-answering tuning. The ACs here are input vectors and intermediate residuals. We also compare against a no-context baseline to establish the performance floor, and a gold reference, given only the right documents, to establish a ceiling. We also consider settings with ideal recall, where gold documents missing from the top $k$ are inserted at random positions, to show that ACs are complementary to more sophisticated retrievers and rerankers that reach higher recall than BM25. Finally, instead of encoding, the untuned 2B model selects a tenth of the results for the 9B to read as text.

\textbf{Results.}
\begin{figure}[t]
  \centering
  \includegraphics[width=1\linewidth]{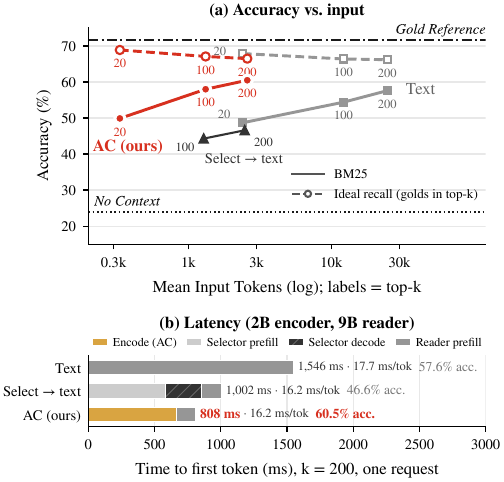}
  \vspace{-1em}
  \caption{Retrieval Q/A results. (a) Accuracy against the reader's mean input tokens; labels give $k$. (b) Time to first token at $k=200$ for one request, by stage.}
  \label{fig:evalRetrievalQA}
\end{figure}
We first consider the BM25 results in \cref{fig:evalRetrievalQA}. The no context floor is at 24.0\% and the gold context ceiling at 71.7\%.
When given the top-k retrieval results as text, the model achieves 48.7\%, 54.4\% and 57.6\% for k equals 20, 100, and 200 respectively.
When given retrieval results as AC vectors however, the model achieves 58.0\% (vs 54.4\% for text) when $k=100$, and does so with 1.3k tokens (vs 12.1k tokens for text). When $k=200$, it achieves 60.5\% (vs 57.6\% for text) with 2.6k tokens (vs 24.6k tokens for text). Both gains are significant (+3.6 and +2.9 points). In fact, ACs with $k=100$ already match text with $k=200$, with about 19$\times$ fewer tokens. A larger $k$ helps because BM25 recall rises with $k$: both gold documents are retrieved for only 57\% of questions when $k=20$.

Using the 2B model to first select a tenth of the results (the same budget as ACs) and then feeding them to the 9B as text performs much worse: 44.3\% at $k=100$ and 46.6\% at $k=200$, no better than text with only $k=20$ (48.7\%) and about 14 points below ACs. The 2B selects both gold documents for only 38\% of questions at $k=200$. ACs also reach the first token $1.9\times$ faster than text at $k=200$ and $1.2\times$ faster than selection (\cref{fig:evalRetrievalQA}b), and generate tokens slightly faster thanks to the shorter context.

With ideal recall, ACs match text at every $k$: 68.9\% vs 67.9\% at $k=20$, 67.1\% vs 66.4\% at $k=100$, and 66.5\% vs 66.2\% at $k=200$, while using 7.2--9.5$\times$ fewer tokens. ACs therefore remain useful on top of better retrieval and reranking: they cut the token cost of whatever the retrieval stack returns at matching accuracies.

\textbf{Takeaway.} This experiment shows that ACs are a Pareto-efficient way of passing retrieval information compared to text: they match (within noise) or exceed text accuracy with an order of magnitude fewer tokens, and at lower latency.

\subsection{Latent Corpus Compression}
\label{sec:corpuscompressionexpt}

\textbf{Overview.}
Latent corpus compression is a type of workload where the aim is to efficiently represent an entire corpus through latent vectors that consume fewer tokens than text. By assuming that the corpus changes infrequently, one can tune the latent vectors offline to improve accuracy and efficiently load them on-demand without an online encoding step. This setting is less realistic than the retrieval Q/A one in \cref{sec:retrievalexpt} which freely supports dynamic corpora, but we want to show that ACs generalize previous work such as Cartridges \cite{eyuboglu2025cartridgeslightweightgeneralpurposelong} and Attention Matching (AM) \cite{zweiger2026fastkvcompactionattention}.

\textbf{Datasets and Benchmarks.}
We evaluate on LongHealth \cite{adams2024longhealthquestionansweringbenchmark}, a question-answering benchmark on long health documents. We follow AM's methodology of aggregating the corpus into four long 60k-token documents, where each group contains five of the original documents (each 12k tokens). Our test set comprises all the original 400 questions of the benchmark. For our training set, we synthesize self-study questions using the Qwen3-4B-Instruct-2507 model. In the results below, we report training tokens as the sum of self-study questions and answers (excluding the documents) to match how previous work is reported.

\textbf{Comparisons.}
We compare against Cartridges and AM on the same Qwen3-4B-Instruct-2507 model \cite{qwen3technicalreport}, rerunning AM's released code and reusing the Cartridges results reported by AM \cite{zweiger2026fastkvcompactionattention}, at 10$\times$ compression. We also add baselines where the model is given the full 60k-token context or the golden 12k-token context as text. Our methods use ACs with $10\times$ compression per aggregated document, so 6k tokens per input in total. To ablate, we showcase the full range of possible ACs: standard uniform KVs, non-uniform KVs (where some layers have more tokens than others but still average out to $10\times$ compression), input-only vectors, and inputs with intermediate residuals.
For AM, we use the AM-HighestAttnKeys closed-form fit policy. ACs start from this fit, but are free to further apply gradient descent to refine the latent values. Following Cartridges, instead of training a general encoder, we directly treat the compressed corpora as trainable parameters. As in Cartridges and AM, the model itself is not adapted: our ACs are read without any LoRA adapter.

\textbf{Results.}
\begin{figure}[t]
  \centering
  \includegraphics[width=1\linewidth]{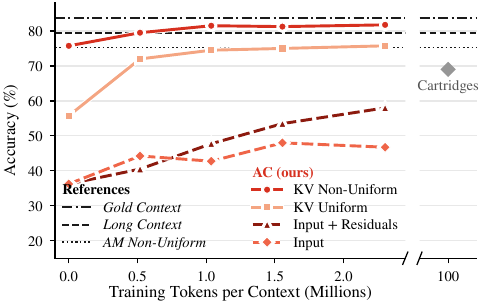}
  \vspace{-1em}
  \caption{Latent Corpus Compression Results. Cartridges is placed at 100M training tokens, the low end of the 100--150M reported by AM.}
  \label{fig:evalCorpusCompression}
\end{figure}
The corpus compression results are shown in \cref{fig:evalCorpusCompression}. The long context and gold context reference achieve accuracies of 79.5\% and 83.8\% respectively. ACs with non-uniform length across layers (AC KV Non-Uniform) match Attention Matching (AM Non-Uniform) before training since they start from the same closed-form fit (75.8\% vs 75.3\%). ACs, however, allow further training. We achieve 79.5\% accuracy with just 0.5M training tokens, matching the long context reference, and further achieve 81.5\% with 1M training tokens. Cartridges, on the other hand, only achieve 69\% accuracy after 100M training tokens. Only ACs reach the long-context reference.

The other variants tend to under-perform the non-uniform KV setting. The uniform KV setting (AC KV Uniform) starts at 55.8\% before training, and only reaches the non-uniform starting point after 2.3M training tokens. It still exceeds Cartridges despite their 100M training tokens (75.8\% vs 69\% accuracy). The input-only and input with residuals have a much lower starting point of 36.3\%. Training with 2.3M tokens only allows them to reach 46.8\% and 58.0\% respectively, though we note that these have not converged yet and could potentially reach higher with more data.

\textbf{Takeaway.} We conclude from this experiment that ACs can outperform all previous work and even reach the long-context reference with the right variant and minimal training. Underperforming variants, however, require more training to become competitive.

\subsection{Agent Trajectory Compaction}
\label{sec:trajcompactionexpt}

\textbf{Overview.}
In this section, we experiment with resumption from compaction, which is a necessary operation in agentic harnesses that handle long tasks. Lossy compaction can have two consequences. First, it can force the agent to recompute useful context, making resolution costlier token-wise. Second, it can lead to terminal accuracy losses when context cannot be recomputed. We thus use the number of continuation tokens required for accuracy-preserving resumption as a good proxy for compaction quality. To isolate the effect of ACs, we limit ourselves to single-agent trajectories with one compaction.

\textbf{Datasets and Benchmarks.}
We consider tasks from Long Code Arena (LCA) Bug Localization \cite{bogomolov2024longcodearena}, a bug finding dataset on large codebases. For the test, we take the first 200 evaluation tasks that a single agent finishes within 20k to 50k tokens. We then cut the trajectories at about 20k tokens, and ask the model to resume from either a text summary of it (regular compaction) or an AC vector. The continuation task is interrupted if the model cannot complete within 50k additional tokens. For the reasons explained above, the quality and additional length of the continuation determines the degree of information loss. As a full-context reference, the same agent resumes from the full, uncompacted prefix. The remaining tasks within the LCA dataset are used for training: general reconstruction first, followed by continuation tuning.

\textbf{Comparisons.}
We compare ACs against the text summarization used in most harnesses. The agent's model in all cases (baselines and ours) is Qwen3.5-9B; it is also the model that generates the compaction summary. For fairness, all variants, tuned or untuned, use the same 20k prefix trajectory generated offline by an agent. We use Qwen3.5-2B augmented with adapter modules as the AC encoder to produce our Hidden Residuals. We showcase a $10\times$ compression ratio.

\textbf{Results.}
\begin{figure*}[t]
  \centering
  \includegraphics[width=1\linewidth]{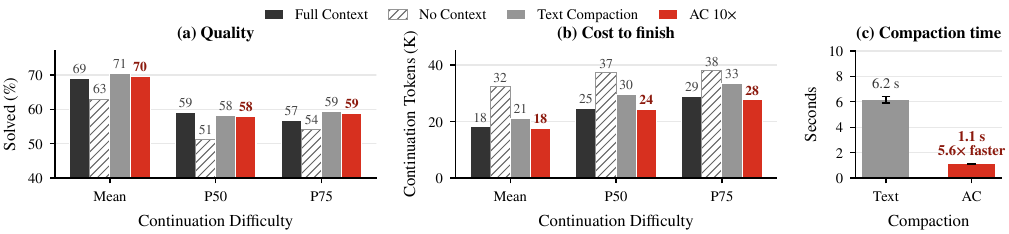}
  \vspace{-1em}
  \caption{Compaction Resumption Results. Continuation difficulty is measured by the amount of additional tokens the original agent run needed to complete the task after the cut; P50 and P75 are the hardest 50\% and 25\% of tasks.}
  \label{fig:evalCompaction}
\end{figure*}
The compaction results are shown in \cref{fig:evalCompaction}. Resuming from ACs preserves the information of the full context: the agent solves 69.5\% of the tasks with 17.6k continuation tokens, versus 69.0\% with 18.1k tokens from the full prefix. A text summary reaches a similar solve rate (70.5\%) but needs 3.5k more tokens to rederive context (21.1k). The gap widens on the hardest tasks: on P75, ACs need 27.7k continuation tokens, which is even lower than the full context's 28.9k, and well below the summary's 33.4k. Without any context, the agent solves only 63.0\% with 32.3k tokens.

We also compare the amount of time taken to compute a text compaction versus a vector compaction in \cref{fig:evalCompaction} on an RTX PRO 6000. Text compaction, being decode-dominant, takes 6.16 seconds on average versus 1.09 s for encoding-based ACs. Computing AC vectors is thus 5.6$\times$ faster and effectively enables agent resumption without delay, with a matching solve rate and fewer tokens to rederive context, making it a strong general improvement.

\textbf{Takeaway.} We conclude from this section that ACs can improve agentic harnesses through better trajectory representation at higher speeds.

\subsection{Multi-Agent Synthesis}
\label{sec:multiagentexpt}
\textbf{Overview.} A common form of test-time compute is to solve a task independently with many subagents, then synthesize their outputs in some form. As the synthesizer has limited context, it often only sees the final answer text and cannot fully judge the quality of each answer through each agent's internal reasoning and context. This section experiments with letting the synthesizer see each subagent's full trajectory through ACs, while the synthesizer's model stays frozen.

\textbf{Datasets and Benchmarks.}
We use the DeepMath-103K dataset \cite{he2025deepmath}. It contains mathematical problems ranked by difficulty from 1-10. We keep problems of difficulty 7 and above, and split them at random within each difficulty band into train, dev and test. Qwen3.5-9B agents with shell and Python tools solve each problem 3 times with different sampling seeds. Synthesis primarily matters when the agents disagree, so we focus on Mixed problems, where one or two of the three runs are right ($k=1$ or $k=2$), and also report accuracy over all test problems. We evaluate 1,709 test problems, 1,124 of them Mixed. Our disjoint dev set is 567 problems.

\textbf{Comparisons.}
The synthesizer's model in all cases (baselines and ours) is Qwen3.5-9B, kept frozen. The baselines include majority vote, and textual synthesis: asking the 9B model to think and then synthesize the answer from the three runs, shown as full runs, as results with trajectory summaries, or as results only. Each textual synthesis is sampled 5 times and we report the average. In AC synthesis, we show the 9B model AC vectors of each run followed by its final answer, and ask which agent is correct. Again, the AC vectors are produced by an adapted Qwen3.5-2B encoder with a $10\times$ compression target. Training follows \cref{sec:approach}, with a task phase in two steps: a reading step, where the reader answers fixed questions about a single run (e.g., ``What did the run conclude from the result in turn $j$?''), then a picking step trained on the correct agent's label. We report the average over the 6 orderings of the three runs (to avoid order-dependent responses). We also give the frozen 9B the full runs as text with the same instruction (textual pick). As a reference, we also train a LoRA adapter so the 9B model picks from the full runs as text.

\textbf{Results.}
\begin{figure*}[t]
  \centering
  \includegraphics[width=1\linewidth]{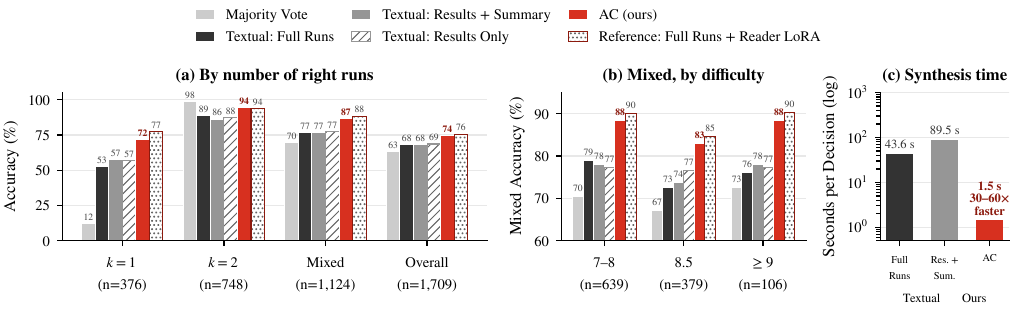}
  \vspace{-1em}
  \caption{Multi-Agent Synthesis Results on the test set. $k$ is the number of the 3 runs that are right; Mixed is $k \in \{1, 2\}$; Overall averages all 1,709 evaluated problems, including those where no run or every run is right. The reader is frozen in every arm except the reference. (c) Seconds per synthesis decision on one RTX PRO 6000.}
  \label{fig:evalMultiAgent}
\end{figure*}
The results are shown in \cref{fig:evalMultiAgent}. On Mixed problems, AC synthesis picks a correct run 86.6\% of the time, versus 76.5\% for textual synthesis from full runs, 76.6\% from results and summaries, and 77.2\% from results only and 69.5\% for majority vote. The gain is largest when only one run is right ($k=1$): AC synthesis reaches 71.5\% versus 52.6--57.3\% for textual synthesis, and 12.2\% for majority vote. Even when the two wrong runs agree on the same answer, AC synthesis finds the right run 73.7\% of the time versus 49.5--54.9\% for textual synthesis and naturally 0\% for majority vote. This indicates that our ACs communicate internal reasoning and that the reader can select answers based on their correctness. With two right runs ($k=2$), AC synthesis reaches 94.2\% versus 86.3--88.5\%. We also compare approaches by problem difficulty, and find ACs to be consistently better: 88.4\%, 83.1\% and 88.4\% for the 7--8, 8.5 and $\geq 9$ ranges, respectively, versus at most 78.9\%, 76.7\% and 78.1\% for textual synthesis. The reading step accounts for 6.9 points of the Mixed result (79.7\% without it). Over all 1,709 evaluated problems, AC synthesis reaches 74.4\% versus 68.2--68.6\% for textual synthesis.

The reference picker, with a LoRA-tuned reader, reaches 88.3\% on Mixed problems, 1.7 points above AC synthesis, mostly on $k=1$. AC synthesis therefore gets most of the way there while leaving the reader untouched.

AC synthesis is also much cheaper than textual synthesis, as shown in \cref{fig:evalMultiAgent}c. One AC synthesis takes 1.45 s on an RTX PRO 6000, against 43.6 s for textual synthesis from full runs and 89.5 s from results and summaries, $30$--$60\times$ faster, since AC synthesis generates no reasoning. A textual pick also generates no reasoning (2.4 s per pick), but reaches only 65.3\% on Mixed.

\textbf{Takeaway.} Synthesis from ACs beats every form of textual synthesis by about 10 points, which is significant, at a fraction of the cost, without training the reader model. We, however, still see a minor gap to reader adaptation with full text context. One interesting observation is that a reader can be turned into a decision model \cite{almeida2026jev, openai2026decisions, microsoft2026decision, google2026decisions} purely via ACs, whereas existing methods train the model itself as a verifier or judge \cite{cobbe2021trainingverifiers, lightman2023letsverifystepbystep, zhang2025generativeverifiers, zheng2023judgingllmasajudge}.

\subsection{Training and Ablations}
\label{sec:trainingablationsexpt}
\textbf{Overview.}
This section studies how to train ACs and which design choices matter most. We consider a controlled HotpotQA setting where the gold documents are randomly placed among the top-20 BM25 results, which removes retrieval errors as a confounding variable. We study several design choices: whether general reconstruction precedes task-specific tuning, whether the reader is adapted or fully frozen, and how much the encoder size matters.

\begin{figure*}[t]
  \centering
  \includegraphics[width=\linewidth]{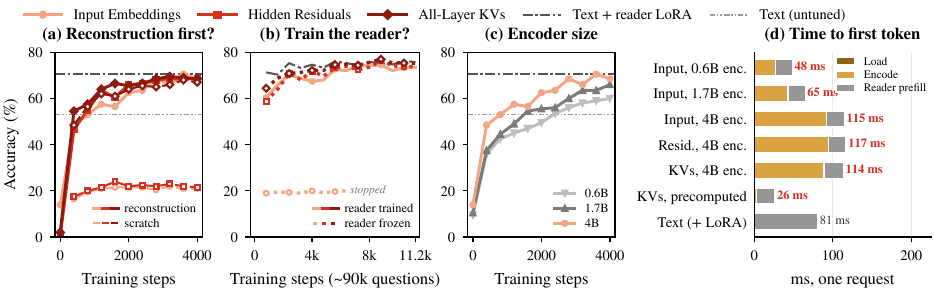}
  \vspace{-1em}
  \caption{Training and ablations on controlled HotpotQA (200 dev questions, gold documents in the top 20; Qwen3-4B-Instruct-2507 reader). (a) Reconstruction first vs.\ task training from scratch. (b) Reader trained vs.\ frozen, trained on about 90k questions (1,000 dev questions; the text + LoRA curve is trained on the same questions). (c) Input-Embedding encoder sizes. (d) Time to first token, one request.}
  \label{fig:trainingablations}
\end{figure*}

\textbf{Setup.}
The reader is Qwen3-4B-Instruct-2507, which allows us to study all write modes, as it is a pure attention model and thus supports All-Layer KVs. We report accuracy on 200 dev questions. For the reader-adaptation ablation (\cref{fig:trainingablations}b), we train on about 90k questions instead (11,200 steps, one pass) and report accuracy on 1,000 dev questions; the text + LoRA reference is trained on the same questions. The full recipe follows \cref{sec:approach}: 2,000 reconstruction steps on FineWeb-Edu \cite{penedo2024fineweb}, then 4,000 task steps on HotpotQA training questions, each step on a batch of 8 examples. TTFT timings are for one request on one RTX PRO 6000. We compare against the reader given the same 20 documents as text, both untuned and tuned with a LoRA trained on the same questions. Note that unlike in \cref{sec:retrievalexpt}, ACs and text always use the same documents, meaning that this setting does not exercise our advantage of being able to pass additional information with fewer tokens. The default encoder is an adapted copy of the reader, and the AC compression target is fixed at $10\times$. For the encoder-size ablation, Qwen3-0.6B and Qwen3-1.7B encoders write Input Embeddings. 

\textbf{Results.}
\textit{Reconstruction first} (\cref{fig:trainingablations}a). With the full recipe, all three write modes reach 68.5\%. This is 15.5 points above the untuned reader on text (53.0\%) and 2 points below the reader with its own adapter on text (70.5\%), while reading $10\times$ fewer tokens. Reconstruction is necessary for Input Embeddings and Hidden Residuals: trained on the task from scratch, they stall near 21\%, close to the no-context floor. All-Layer KVs learn the task without it (67.0\%).

\textit{Reader adaptation} (\cref{fig:trainingablations}b). Freezing the reader's adapter, so that only the encoder learns, isolates the value of adapting the model. We find that with enough data, the encoder alone suffices. Trained on about 90k questions with the reader fully frozen, All-Layer KVs (trained from scratch, as they do not need reconstruction) reach 75.2\% and Hidden Residuals 73.8\%, against 75.7\% for text with a reader LoRA trained on the same questions. Input Embeddings are the exception: with a frozen reader, their reconstruction already stalls (held-out NLL of 2.3, versus 0.05 with the reader trained), and task accuracy stays near 20\%, the no-context floor. That run was stopped after about 52k questions. With the reader trained, Input Embeddings reach 73.5\%.

\textit{Encoder size} (\cref{fig:trainingablations}c). Smaller encoders trade accuracy for speed: the 0.6B and 1.7B encoders reach 60.0\% and 66.0\%, against 68.5\% for the 4B, all above the untuned reader on text. Their accuracy was still slowly rising when training ended.

\textit{Time to first token} (\cref{fig:trainingablations}d). ACs shorten the reader's prefill but pay for an encoder pass. With the 0.6B and 1.7B encoders, ACs reach the first token in 48 and 65\,ms, against 81\,ms for text. A 4B encoder is slower than text at this short context (114--117\,ms for every write mode). Note that the $1.9\times$ speedup of \cref{sec:retrievalexpt} comes from an encoder smaller than the reader and ten times more documents. When the documents are turned into ACs in advance, as in corpus compression, All-Layer KVs reach the first token in 26\,ms.

\textbf{Takeaway.} Reconstruction before task training is necessary for Input Embeddings and Hidden Residuals. With enough task data, the reader can stay fully frozen: All-Layer KVs come within 0.5 points of a reader LoRA on text, and Hidden Residuals within 1.9 points, while Input Embeddings need the reader adapted. The encoder size then sets the trade-off between accuracy and speed for the same amount of training.

\section{Related Work}

\textbf{Harness design and harness/model co-design.}
Automated harness design keeps the model fixed and searches over agent code or workflows \cite{hu2024automateddesignagenticsystems, zhang2024aflowautomatingagenticworkflow, zhang2025darwingodelmachineopenended, lee2026metaharnessendtoendoptimizationmodel} or over prompts \cite{agrawal2026gepareflectivepromptevolution}; Tressoir unifies online, offline and human-in-the-loop design and evolution of multi-agent systems \cite{ngom2026tressoirunifyingonlineoffline}. Agent post-training instead fine-tunes or RL-trains the model inside a given harness \cite{chen2023fireacttowardlanguageagent, pan2025trainingsoftwareengineeringagents, jin2025searchr1trainingllmsreason}. Joint methods alternate weight updates with harness search \cite{kim2026whalesimplerecipejoint} or optimize weights and prompts together \cite{soylu2024finetuningpromptoptimizationtwo, bo2026promptparametercooptimizationlarge}. All of these change code, prompts or weights but keep the token interface. ACs add AC encoders and write modes to this design space and are complementary; our reader model can also take a LoRA adapter.

\textbf{Multimodal and structured-data encoders.}
Multimodal models \cite{li2023blip2bootstrappinglanguageimagepretraining, liu2023visualinstructiontuning} and models for graphs, tables, point clouds and molecules \cite{perozzi2024letyourgraphdo, su2024tablegpt2largemultimodal, xu2024pointllmempoweringlarge, liu2023molcamoleculargraph} connect a side encoder to the language model for each input modality. Most write the encoder's outputs to the input embeddings; Flamingo instead adds gated cross-attention layers \cite{alayrac2022flamingovisuallanguagemodel}, and Qwen3-VL also adds visual features to the hidden states of the first three LLM layers \cite{bai2025qwen3vltechnicalreport}, similar to Hidden Residuals. ACs apply this mechanism to the harness's own data, with encoders declared by the harness.

\textbf{Compressing context into latent values.}
Context compressors train a model to turn text into a few tokens, vectors or per-layer keys and values that it then conditions on \cite{mu2023learningcompresspromptsgist, ge2024incontextautoencodercontextcompression, zhang2024longcontextcompressionactivation}, or to read a small encoder's output through cross-attention \cite{yen2024longcontextlanguagemodelingparallel}. Closest to our experiments are xRAG, which maps a retriever's embedding of each document into the model as one token \cite{cheng2024xragextremecontextcompression}, as in our retrieval QA setting, and LLoCO, which compresses long contexts offline and adds in-domain LoRA fine-tuning \cite{tan2024lloco}, as in corpus compression. Each method fixes the encoder, what it compresses and where the result is written; with ACs, the harness makes these choices at any turn.

\textbf{Trained, fitted and evicted KV caches.}
Prefix-Tuning, Cartridges and Attention Matching learn or fit compact KVs for a fixed task or document (\citealp{li2021prefixtuningoptimizingcontinuousprompts}; \mbox{\citealp{eyuboglu2025cartridgeslightweightgeneralpurposelong}}; \citealp{zweiger2026fastkvcompactionattention}). All-Layer KVs include this case (our corpus compression experiment refines the Attention Matching fit by gradient descent) and add KVs computed online by AC encoders. Methods that shrink an existing cache by evicting entries (\citealp{zhang2023h2oheavyhitteroracle}; \mbox{\citealp{li2024snapkvllmknowslooking}}; \citealp{kim2025kvzipqueryagnostickvcache}) are orthogonal.

\textbf{Latent communication between agents.}
Latent multi-agent methods replace text messages between models with expected output embeddings \cite{pham2024letmodelsspeakciphers}, KV caches \cite{fu2026cachetocachedirectsemanticcommunication, shi2026kvcommenablingefficientllm, zou2026latentcollaborationmultiagentsystems}, last-layer hidden states \cite{du2026enablingagentscommunicateentirely} or latent thoughts extracted from agent states \cite{zheng2025thoughtcommunicationmultiagentcollaboration}, all derived from the sender's internal states. In our multi-agent experiment, a harness-declared AC encoder instead reads each subagent's full trajectory, so the subagents run unchanged.

\textbf{Context management in agents.}
Long-horizon agents often summarize their history as it grows, which can lose critical details. Context-Folding and AgentFold train agents to fold completed sub-tasks into a condensed record \cite{sun2025scalinglonghorizonllmagent, ye2025agentfoldlonghorizonwebagents}, ACON optimizes compression guidelines \cite{kang2026aconoptimizingcontextcompression}, and MEM1 trains agents to keep a compact internal state \cite{zhou2025mem1learningsynergizememory}. These methods improve what the agent keeps in its context; ACs change how it is represented, and the two compose.

\section{Conclusion}

In conclusion, we argued that harness/model co-design should extend to the architectural level, allowing a harness to communicate with a model beyond its native token channel. ACs let the harness program encoders that turn arbitrary information into latent values written as input embeddings, hidden residuals, or KV pairs. Our method remains compatible with the completions API and applies to any harness. Across four workloads, ACs make visible information that harnesses currently discard, be it retrieval results, long-context documents, compactions or subagent trajectories, while keeping the model itself frozen. We also provide insights for training ACs with each write mode, including when the model itself can stay frozen, and judging accuracy/efficiency tradeoffs.

\bibliography{references}

\begin{thebibliography}{69}
\providecommand{\natexlab}[1]{#1}
\providecommand{\url}[1]{\texttt{#1}}
\expandafter\ifx\csname urlstyle\endcsname\relax
  \providecommand{\doi}[1]{doi: #1}\else
  \providecommand{\doi}{doi: \begingroup \urlstyle{rm}\Url}\fi

\bibitem[Adams et~al.(2025)Adams, Busch, Han, Excoffier, Ortala, Löser, Aerts, Kather, Truhn, and Bressem]{adams2024longhealthquestionansweringbenchmark}
Adams, L., Busch, F., Han, T., Excoffier, J.-B., Ortala, M., Löser, A., Aerts, H. J. W.~L., Kather, J.~N., Truhn, D., and Bressem, K.
\newblock {LongHealth: A Question Answering Benchmark with Long Clinical Documents}.
\newblock \emph{Journal of Healthcare Informatics Research}, 9:\penalty0 280--296, 2025.
\newblock \doi{10.1007/s41666-025-00204-w}.
\newblock URL \url{https://arxiv.org/abs/2401.14490}.

\bibitem[Agrawal et~al.(2026)Agrawal, Tan, Soylu, Ziems, Khare, Opsahl-Ong, Singhvi, Shandilya, Ryan, Jiang, Potts, Sen, Dimakis, Stoica, Klein, Zaharia, and Khattab]{agrawal2026gepareflectivepromptevolution}
Agrawal, L.~A., Tan, S., Soylu, D., Ziems, N., Khare, R., Opsahl-Ong, K., Singhvi, A., Shandilya, H., Ryan, M.~J., Jiang, M., Potts, C., Sen, K., Dimakis, A.~G., Stoica, I., Klein, D., Zaharia, M., and Khattab, O.
\newblock {GEPA: Reflective Prompt Evolution Can Outperform Reinforcement Learning}.
\newblock In \emph{International Conference on Learning Representations (ICLR)}, 2026.
\newblock URL \url{https://arxiv.org/abs/2507.19457}.

\bibitem[Alayrac et~al.(2022)Alayrac, Donahue, Luc, Miech, Barr, Hasson, Lenc, Mensch, Millican, Reynolds, Ring, Rutherford, Cabi, Han, Gong, Samangooei, Monteiro, Menick, Borgeaud, Brock, Nematzadeh, Sharifzadeh, Binkowski, Barreira, Vinyals, Zisserman, and Simonyan]{alayrac2022flamingovisuallanguagemodel}
Alayrac, J.-B., Donahue, J., Luc, P., Miech, A., Barr, I., Hasson, Y., Lenc, K., Mensch, A., Millican, K., Reynolds, M., Ring, R., Rutherford, E., Cabi, S., Han, T., Gong, Z., Samangooei, S., Monteiro, M., Menick, J., Borgeaud, S., Brock, A., Nematzadeh, A., Sharifzadeh, S., Binkowski, M., Barreira, R., Vinyals, O., Zisserman, A., and Simonyan, K.
\newblock {Flamingo: a Visual Language Model for Few-Shot Learning}.
\newblock In \emph{Advances in Neural Information Processing Systems (NeurIPS)}, 2022.
\newblock URL \url{https://arxiv.org/abs/2204.14198}.

\bibitem[Almeida(2026)]{almeida2026jev}
Almeida, D.
\newblock {Introducing System One Models \& Jev}.
\newblock TypeSafe AI blog, \url{https://typesafe.ai/blog/introducing-system-one-models-and-jev}, 2026.

\bibitem[Bai et~al.(2025)Bai, Cai, Chen, Chen, Chen, Cheng, Deng, Ding, Gao, Ge, Ge, Guo, Huang, Huang, Huang, Hui, Jiang, Li, Li, Li, Li, Lin, Lin, Liu, Liu, Liu, Liu, Liu, Liu, Lu, Luo, Lv, Men, Meng, Ren, Ren, Song, Sun, Tang, Tu, Wan, Wang, Wang, Wang, Wang, Xie, Xu, Xu, Xu, Yang, Yang, Yang, Yang, Yu, Zhang, Zhang, Zhang, Zheng, Zhong, Zhou, Zhou, Zhou, Zhu, and Zhu]{bai2025qwen3vltechnicalreport}
Bai, S., Cai, Y., Chen, R., Chen, K., Chen, X., Cheng, Z., Deng, L., Ding, W., Gao, C., Ge, C., Ge, W., Guo, Z., Huang, Q., Huang, J., Huang, F., Hui, B., Jiang, S., Li, Z., Li, M., Li, M., Li, K., Lin, Z., Lin, J., Liu, X., Liu, J., Liu, C., Liu, Y., Liu, D., Liu, S., Lu, D., Luo, R., Lv, C., Men, R., Meng, L., Ren, X., Ren, X., Song, S., Sun, Y., Tang, J., Tu, J., Wan, J., Wang, P., Wang, P., Wang, Q., Wang, Y., Xie, T., Xu, Y., Xu, H., Xu, J., Yang, Z., Yang, M., Yang, J., Yang, A., Yu, B., Zhang, F., Zhang, H., Zhang, X., Zheng, B., Zhong, H., Zhou, J., Zhou, F., Zhou, J., Zhu, Y., and Zhu, K.
\newblock {Qwen3-VL Technical Report}.
\newblock arXiv preprint arXiv:2511.21631, 2025.
\newblock URL \url{https://arxiv.org/abs/2511.21631}.

\bibitem[Bo et~al.(2026)Bo, Li, Sun, Dai, Zhang, Tian, Chen, and Dong]{bo2026promptparametercooptimizationlarge}
Bo, X., Li, R., Sun, Z., Dai, Q., Zhang, Z., Tian, Z., Chen, X., and Dong, Z.
\newblock {Prompt and Parameter Co-Optimization for Large Language Models}.
\newblock In \emph{International Conference on Learning Representations (ICLR)}, 2026.
\newblock URL \url{https://arxiv.org/abs/2509.24245}.

\bibitem[Bogomolov et~al.(2024)Bogomolov, Eliseeva, Galimzyanov, Glukhov, Shapkin, Tigina, Golubev, Kovrigin, van Deursen, Izadi, and Bryksin]{bogomolov2024longcodearena}
Bogomolov, E., Eliseeva, A., Galimzyanov, T., Glukhov, E., Shapkin, A., Tigina, M., Golubev, Y., Kovrigin, A., van Deursen, A., Izadi, M., and Bryksin, T.
\newblock {Long Code Arena: a Set of Benchmarks for Long-Context Code Models}.
\newblock arXiv preprint arXiv:2406.11612, 2024.
\newblock URL \url{https://arxiv.org/abs/2406.11612}.

\bibitem[Chen et~al.(2023)Chen, Shu, Shareghi, Collier, Narasimhan, and Yao]{chen2023fireacttowardlanguageagent}
Chen, B., Shu, C., Shareghi, E., Collier, N., Narasimhan, K., and Yao, S.
\newblock {FireAct: Toward Language Agent Fine-tuning}.
\newblock arXiv preprint arXiv:2310.05915, 2023.
\newblock URL \url{https://arxiv.org/abs/2310.05915}.

\bibitem[Cheng et~al.(2024)Cheng, Wang, Zhang, Ge, Chen, Wei, Zhang, and Zhao]{cheng2024xragextremecontextcompression}
Cheng, X., Wang, X., Zhang, X., Ge, T., Chen, S.-Q., Wei, F., Zhang, H., and Zhao, D.
\newblock {xRAG: Extreme Context Compression for Retrieval-augmented Generation with One Token}.
\newblock In \emph{Advances in Neural Information Processing Systems (NeurIPS)}, 2024.
\newblock URL \url{https://arxiv.org/abs/2405.13792}.

\bibitem[Chu et~al.(2024)Chu, Xu, Yang, Wei, Wei, Guo, Leng, Lv, He, Lin, Zhou, and Zhou]{chu2024qwen2audiotechnicalreport}
Chu, Y., Xu, J., Yang, Q., Wei, H., Wei, X., Guo, Z., Leng, Y., Lv, Y., He, J., Lin, J., Zhou, C., and Zhou, J.
\newblock {Qwen2-Audio Technical Report}.
\newblock arXiv preprint arXiv:2407.10759, 2024.
\newblock URL \url{https://arxiv.org/abs/2407.10759}.

\bibitem[Cobbe et~al.(2021)Cobbe, Kosaraju, Bavarian, Chen, Jun, Kaiser, Plappert, Tworek, Hilton, Nakano, Hesse, and Schulman]{cobbe2021trainingverifiers}
Cobbe, K., Kosaraju, V., Bavarian, M., Chen, M., Jun, H., Kaiser, L., Plappert, M., Tworek, J., Hilton, J., Nakano, R., Hesse, C., and Schulman, J.
\newblock {Training Verifiers to Solve Math Word Problems}.
\newblock arXiv preprint arXiv:2110.14168, 2021.
\newblock URL \url{https://arxiv.org/abs/2110.14168}.

\bibitem[Dong et~al.(2023)Dong, Xiong, Goyal, Zhang, Chow, Pan, Diao, Zhang, Shum, and Zhang]{dong2023raftrewardrankedfinetuning}
Dong, H., Xiong, W., Goyal, D., Zhang, Y., Chow, W., Pan, R., Diao, S., Zhang, J., Shum, K., and Zhang, T.
\newblock {RAFT: Reward rAnked FineTuning for Generative Foundation Model Alignment}.
\newblock \emph{Transactions on Machine Learning Research}, 2023.
\newblock URL \url{https://arxiv.org/abs/2304.06767}.

\bibitem[Dosovitskiy et~al.(2021)Dosovitskiy, Beyer, Kolesnikov, Weissenborn, Zhai, Unterthiner, Dehghani, Minderer, Heigold, Gelly, Uszkoreit, and Houlsby]{dosovitskiy2020imageworth16x16words}
Dosovitskiy, A., Beyer, L., Kolesnikov, A., Weissenborn, D., Zhai, X., Unterthiner, T., Dehghani, M., Minderer, M., Heigold, G., Gelly, S., Uszkoreit, J., and Houlsby, N.
\newblock {An Image is Worth 16x16 Words: Transformers for Image Recognition at Scale}.
\newblock In \emph{International Conference on Learning Representations (ICLR)}, 2021.
\newblock URL \url{https://arxiv.org/abs/2010.11929}.

\bibitem[Du et~al.(2026)Du, Wang, Bai, Cao, Zhu, Cheng, Zheng, Chen, and Ying]{du2026enablingagentscommunicateentirely}
Du, Z., Wang, R., Bai, H., Cao, Z., Zhu, X., Cheng, Y., Zheng, B., Chen, W., and Ying, H.
\newblock {Enabling Agents to Communicate Entirely in Latent Space}.
\newblock In \emph{Annual Meeting of the Association for Computational Linguistics (ACL)}, 2026.
\newblock URL \url{https://arxiv.org/abs/2511.09149}.

\bibitem[Eyuboglu et~al.(2025)Eyuboglu, Ehrlich, Arora, Guha, Zinsley, Liu, Tennien, Rudra, Zou, Mirhoseini, and Re]{eyuboglu2025cartridgeslightweightgeneralpurposelong}
Eyuboglu, S., Ehrlich, R., Arora, S., Guha, N., Zinsley, D., Liu, E., Tennien, W., Rudra, A., Zou, J., Mirhoseini, A., and Re, C.
\newblock {Cartridges: Lightweight and general-purpose long context representations via self-study}.
\newblock arXiv preprint arXiv:2506.06266, 2025.
\newblock URL \url{https://arxiv.org/abs/2506.06266}.

\bibitem[Fu et~al.(2026)Fu, Min, Zhang, Yan, Dai, Ouyang, and Wang]{fu2026cachetocachedirectsemanticcommunication}
Fu, T., Min, Z., Zhang, H., Yan, J., Dai, G., Ouyang, W., and Wang, Y.
\newblock {Cache-to-Cache: Direct Semantic Communication Between Large Language Models}.
\newblock In \emph{International Conference on Learning Representations (ICLR)}, 2026.
\newblock URL \url{https://arxiv.org/abs/2510.03215}.

\bibitem[Ge et~al.(2024)Ge, Hu, Wang, Wang, Chen, and Wei]{ge2024incontextautoencodercontextcompression}
Ge, T., Hu, J., Wang, L., Wang, X., Chen, S.-Q., and Wei, F.
\newblock {In-context Autoencoder for Context Compression in a Large Language Model}.
\newblock In \emph{International Conference on Learning Representations (ICLR)}, 2024.
\newblock URL \url{https://arxiv.org/abs/2307.06945}.

\bibitem[{Google}(2026)]{google2026decisions}
{Google}.
\newblock {Decisions API}.
\newblock Gemini API documentation, \url{https://aistudio.google.com/docs/decisions-api}, 2026.

\bibitem[Gulcehre et~al.(2023)Gulcehre, Paine, Srinivasan, Konyushkova, Weerts, Sharma, Siddhant, Ahern, Wang, Gu, Macherey, Doucet, Firat, and de~Freitas]{gulcehre2023reinforcedselftrainingrestlanguage}
Gulcehre, C., Paine, T.~L., Srinivasan, S., Konyushkova, K., Weerts, L., Sharma, A., Siddhant, A., Ahern, A., Wang, M., Gu, C., Macherey, W., Doucet, A., Firat, O., and de~Freitas, N.
\newblock {Reinforced Self-Training (ReST) for Language Modeling}.
\newblock arXiv preprint arXiv:2308.08998, 2023.
\newblock URL \url{https://arxiv.org/abs/2308.08998}.

\bibitem[He et~al.(2025)He, Liang, Xu, Liu, Chen, Wang, Song, Yu, Liang, Wang, Zhang, Wang, Tu, Mi, and Yu]{he2025deepmath}
He, Z., Liang, T., Xu, J., Liu, Q., Chen, X., Wang, Y., Song, L., Yu, D., Liang, Z., Wang, W., Zhang, Z., Wang, R., Tu, Z., Mi, H., and Yu, D.
\newblock {DeepMath-103K: A Large-Scale, Challenging, Decontaminated, and Verifiable Mathematical Dataset for Advancing Reasoning}.
\newblock arXiv preprint arXiv:2504.11456, 2025.
\newblock URL \url{https://arxiv.org/abs/2504.11456}.

\bibitem[Hu et~al.(2022)Hu, Shen, Wallis, Allen-Zhu, Li, Wang, Wang, and Chen]{hu2022lora}
Hu, E.~J., Shen, Y., Wallis, P., Allen-Zhu, Z., Li, Y., Wang, S., Wang, L., and Chen, W.
\newblock {LoRA: Low-Rank Adaptation of Large Language Models}.
\newblock In \emph{International Conference on Learning Representations (ICLR)}, 2022.
\newblock URL \url{https://arxiv.org/abs/2106.09685}.

\bibitem[Hu et~al.(2025)Hu, Lu, and Clune]{hu2024automateddesignagenticsystems}
Hu, S., Lu, C., and Clune, J.
\newblock {Automated Design of Agentic Systems}.
\newblock In \emph{International Conference on Learning Representations (ICLR)}, 2025.
\newblock URL \url{https://arxiv.org/abs/2408.08435}.

\bibitem[Jin et~al.(2025)Jin, Zeng, Yue, Yoon, Arik, Wang, Zamani, and Han]{jin2025searchr1trainingllmsreason}
Jin, B., Zeng, H., Yue, Z., Yoon, J., Arik, S., Wang, D., Zamani, H., and Han, J.
\newblock {Search-R1: Training LLMs to Reason and Leverage Search Engines with Reinforcement Learning}.
\newblock arXiv preprint arXiv:2503.09516, 2025.
\newblock URL \url{https://arxiv.org/abs/2503.09516}.

\bibitem[Kang et~al.(2026)Kang, Chen, Han, Inan, Wutschitz, Chen, Sim, and Rajmohan]{kang2026aconoptimizingcontextcompression}
Kang, M., Chen, W.-N., Han, D., Inan, H.~A., Wutschitz, L., Chen, Y., Sim, R., and Rajmohan, S.
\newblock {ACON: Optimizing Context Compression for Long-horizon LLM Agents}.
\newblock In \emph{Proceedings of the 43rd International Conference on Machine Learning (ICML)}, 2026.
\newblock URL \url{https://arxiv.org/abs/2510.00615}.

\bibitem[Kim et~al.(2026)Kim, Lee, Lee, Finn, and Lee]{kim2026whalesimplerecipejoint}
Kim, H., Lee, Y., Lee, G., Finn, C., and Lee, K.
\newblock {WHALE: A Simple Recipe for Joint Harness-Weight Optimization}.
\newblock arXiv preprint arXiv:2609.00196, 2026.
\newblock URL \url{https://arxiv.org/abs/2609.00196}.

\bibitem[Kim et~al.(2025)Kim, Kim, Kwon, Lee, Yun, and Song]{kim2025kvzipqueryagnostickvcache}
Kim, J.-H., Kim, J., Kwon, S., Lee, J.~W., Yun, S., and Song, H.~O.
\newblock {KVzip: Query-Agnostic KV Cache Compression with Context Reconstruction}.
\newblock In \emph{Advances in Neural Information Processing Systems (NeurIPS)}, 2025.
\newblock URL \url{https://arxiv.org/abs/2505.23416}.

\bibitem[Kwon et~al.(2023)Kwon, Li, Zhuang, Sheng, Zheng, Yu, Gonzalez, Zhang, and Stoica]{kwon2023efficientmemorymanagementlarge}
Kwon, W., Li, Z., Zhuang, S., Sheng, Y., Zheng, L., Yu, C.~H., Gonzalez, J.~E., Zhang, H., and Stoica, I.
\newblock {Efficient Memory Management for Large Language Model Serving with PagedAttention}.
\newblock In \emph{Proceedings of the 29th Symposium on Operating Systems Principles (SOSP)}, 2023.
\newblock URL \url{https://arxiv.org/abs/2309.06180}.

\bibitem[Lee et~al.(2026)Lee, Nair, Zhang, Lee, Khattab, and Finn]{lee2026metaharnessendtoendoptimizationmodel}
Lee, Y., Nair, R., Zhang, Q., Lee, K., Khattab, O., and Finn, C.
\newblock {Meta-Harness: End-to-End Optimization of Model Harnesses}.
\newblock arXiv preprint arXiv:2603.28052, 2026.
\newblock URL \url{https://arxiv.org/abs/2603.28052}.

\bibitem[Li et~al.(2023)Li, Li, Savarese, and Hoi]{li2023blip2bootstrappinglanguageimagepretraining}
Li, J., Li, D., Savarese, S., and Hoi, S.
\newblock {BLIP-2: Bootstrapping Language-Image Pre-training with Frozen Image Encoders and Large Language Models}.
\newblock In \emph{International Conference on Machine Learning (ICML)}, 2023.
\newblock URL \url{https://arxiv.org/abs/2301.12597}.

\bibitem[Li \& Liang(2021)Li and Liang]{li2021prefixtuningoptimizingcontinuousprompts}
Li, X.~L. and Liang, P.
\newblock {Prefix-Tuning: Optimizing Continuous Prompts for Generation}.
\newblock In \emph{Proceedings of the 59th Annual Meeting of the Association for Computational Linguistics and the 11th International Joint Conference on Natural Language Processing (ACL-IJCNLP)}, pp.\  4582--4597, 2021.
\newblock URL \url{https://arxiv.org/abs/2101.00190}.

\bibitem[Li et~al.(2024)Li, Huang, Yang, Venkitesh, Locatelli, Ye, Cai, Lewis, and Chen]{li2024snapkvllmknowslooking}
Li, Y., Huang, Y., Yang, B., Venkitesh, B., Locatelli, A., Ye, H., Cai, T., Lewis, P., and Chen, D.
\newblock {SnapKV: LLM Knows What You are Looking for Before Generation}.
\newblock In \emph{Advances in Neural Information Processing Systems (NeurIPS)}, 2024.
\newblock URL \url{https://arxiv.org/abs/2404.14469}.

\bibitem[Lightman et~al.(2023)Lightman, Kosaraju, Burda, Edwards, Baker, Lee, Leike, Schulman, Sutskever, and Cobbe]{lightman2023letsverifystepbystep}
Lightman, H., Kosaraju, V., Burda, Y., Edwards, H., Baker, B., Lee, T., Leike, J., Schulman, J., Sutskever, I., and Cobbe, K.
\newblock {Let's Verify Step by Step}.
\newblock arXiv preprint arXiv:2305.20050, 2023.
\newblock URL \url{https://arxiv.org/abs/2305.20050}.

\bibitem[Liu et~al.(2023{\natexlab{a}})Liu, Li, Wu, and Lee]{liu2023visualinstructiontuning}
Liu, H., Li, C., Wu, Q., and Lee, Y.~J.
\newblock {Visual Instruction Tuning}.
\newblock In \emph{Advances in Neural Information Processing Systems (NeurIPS)}, 2023{\natexlab{a}}.
\newblock URL \url{https://arxiv.org/abs/2304.08485}.

\bibitem[Liu et~al.(2023{\natexlab{b}})Liu, Li, Luo, Fei, Cao, Kawaguchi, Wang, and Chua]{liu2023molcamoleculargraph}
Liu, Z., Li, S., Luo, Y., Fei, H., Cao, Y., Kawaguchi, K., Wang, X., and Chua, T.-S.
\newblock {MolCA: Molecular Graph-Language Modeling with Cross-Modal Projector and Uni-Modal Adapter}.
\newblock In \emph{Proceedings of the 2023 Conference on Empirical Methods in Natural Language Processing}, pp.\  15623--15638, 2023{\natexlab{b}}.
\newblock URL \url{https://arxiv.org/abs/2310.12798}.

\bibitem[{Microsoft}(2026)]{microsoft2026decision}
{Microsoft}.
\newblock {Deploy and use Microsoft-Decision-1.1 in Microsoft Foundry}.
\newblock Microsoft Learn, \url{https://learn.microsoft.com/en-us/azure/foundry/foundry-models/how-to/use-foundry-models-microsoft-decision}, 2026.

\bibitem[Mu et~al.(2023)Mu, Li, and Goodman]{mu2023learningcompresspromptsgist}
Mu, J., Li, X.~L., and Goodman, N.
\newblock {Learning to Compress Prompts with Gist Tokens}.
\newblock In \emph{Advances in Neural Information Processing Systems (NeurIPS)}, 2023.
\newblock URL \url{https://arxiv.org/abs/2304.08467}.

\bibitem[Ngom et~al.(2026)Ngom, Wu, Mohoney, Moore, Zhang, Madden, and Kraska]{ngom2026tressoirunifyingonlineoffline}
Ngom, A.~L., Wu, Z., Mohoney, J., Moore, J., Zhang, A., Madden, S., and Kraska, T.
\newblock {Tressoir: Unifying Online, Offline, and {HIL} Design and Evolution of Multi-Agent Systems via Interpretable Blueprints}.
\newblock In \emph{Proceedings of the ACM Conference on AI and Agentic Systems (CAIS)}, pp.\  46--60, 2026.
\newblock \doi{10.1145/3786335.3813143}.
\newblock URL \url{https://doi.org/10.1145/3786335.3813143}.

\bibitem[{OpenAI}(2026)]{openai2026decisions}
{OpenAI}.
\newblock {Decisions}.
\newblock OpenAI API documentation, \url{https://developers.openai.com/api/docs/guides/decisions}, 2026.

\bibitem[Pan et~al.(2025)Pan, Wang, Neubig, Jaitly, Ji, Suhr, and Zhang]{pan2025trainingsoftwareengineeringagents}
Pan, J., Wang, X., Neubig, G., Jaitly, N., Ji, H., Suhr, A., and Zhang, Y.
\newblock {Training Software Engineering Agents and Verifiers with SWE-Gym}.
\newblock In \emph{Proceedings of the 42nd International Conference on Machine Learning (ICML)}, 2025.
\newblock URL \url{https://arxiv.org/abs/2412.21139}.

\bibitem[Penedo et~al.(2024)Penedo, Kydlíček, {Ben Allal}, Lozhkov, Mitchell, Raffel, {von Werra}, and Wolf]{penedo2024fineweb}
Penedo, G., Kydlíček, H., {Ben Allal}, L., Lozhkov, A., Mitchell, M., Raffel, C., {von Werra}, L., and Wolf, T.
\newblock {The FineWeb Datasets: Decanting the Web for the Finest Text Data at Scale}.
\newblock In \emph{Advances in Neural Information Processing Systems (NeurIPS), Datasets and Benchmarks Track}, 2024.
\newblock URL \url{https://arxiv.org/abs/2406.17557}.

\bibitem[Perozzi et~al.(2024)Perozzi, Fatemi, Zelle, Tsitsulin, Kazemi, Al-Rfou, and Halcrow]{perozzi2024letyourgraphdo}
Perozzi, B., Fatemi, B., Zelle, D., Tsitsulin, A., Kazemi, M., Al-Rfou, R., and Halcrow, J.
\newblock {Let Your Graph Do the Talking: Encoding Structured Data for LLMs}.
\newblock arXiv preprint arXiv:2402.05862, 2024.
\newblock URL \url{https://arxiv.org/abs/2402.05862}.

\bibitem[Pham et~al.(2024)Pham, Liu, Yang, Chen, Liu, Yuan, Plummer, Wang, and Yang]{pham2024letmodelsspeakciphers}
Pham, C., Liu, B., Yang, Y., Chen, Z., Liu, T., Yuan, J., Plummer, B.~A., Wang, Z., and Yang, H.
\newblock {Let Models Speak Ciphers: Multiagent Debate through Embeddings}.
\newblock In \emph{International Conference on Learning Representations (ICLR)}, 2024.
\newblock URL \url{https://arxiv.org/abs/2310.06272}.

\bibitem[Radford et~al.(2023)Radford, Kim, Xu, Brockman, McLeavey, and Sutskever]{radford2022robustspeechrecognitionlargescale}
Radford, A., Kim, J.~W., Xu, T., Brockman, G., McLeavey, C., and Sutskever, I.
\newblock {Robust Speech Recognition via Large-Scale Weak Supervision}.
\newblock In \emph{International Conference on Machine Learning (ICML)}, pp.\  28492--28518, 2023.
\newblock URL \url{https://arxiv.org/abs/2212.04356}.

\bibitem[Robertson \& Zaragoza(2009)Robertson and Zaragoza]{robertson2009bm25}
Robertson, S. and Zaragoza, H.
\newblock {The Probabilistic Relevance Framework: BM25 and Beyond}.
\newblock \emph{Foundations and Trends in Information Retrieval}, 3\penalty0 (4):\penalty0 333--389, 2009.

\bibitem[Shao et~al.(2024)Shao, Wang, Zhu, Xu, Song, Bi, Zhang, Zhang, Li, Wu, and Guo]{shao2024deepseekmath}
Shao, Z., Wang, P., Zhu, Q., Xu, R., Song, J., Bi, X., Zhang, H., Zhang, M., Li, Y.~K., Wu, Y., and Guo, D.
\newblock {DeepSeekMath: Pushing the Limits of Mathematical Reasoning in Open Language Models}.
\newblock arXiv preprint arXiv:2402.03300, 2024.
\newblock URL \url{https://arxiv.org/abs/2402.03300}.

\bibitem[Shi et~al.(2026)Shi, Chiesa, Maguire, and Kostic]{shi2026kvcommenablingefficientllm}
Shi, X., Chiesa, M., Maguire, G.~Q., and Kostic, D.
\newblock {KVComm: Enabling Efficient LLM Communication through Selective KV Sharing}.
\newblock In \emph{International Conference on Learning Representations (ICLR)}, 2026.
\newblock URL \url{https://arxiv.org/abs/2510.03346}.

\bibitem[Soylu et~al.(2024)Soylu, Potts, and Khattab]{soylu2024finetuningpromptoptimizationtwo}
Soylu, D., Potts, C., and Khattab, O.
\newblock {Fine-Tuning and Prompt Optimization: Two Great Steps that Work Better Together}.
\newblock In \emph{Proceedings of the 2024 Conference on Empirical Methods in Natural Language Processing (EMNLP)}, 2024.
\newblock URL \url{https://arxiv.org/abs/2407.10930}.

\bibitem[Su et~al.(2024)Su, Wang, Ye, Zhou, Zhang, Chen, Zhu, Wang, Xu, Chen, Li, Lan, Tian, Yuan, Zhao, Zhou, Shou, Zha, Long, Li, Wu, Zhang, Huang, Yang, Zhang, Ye, Zhu, Hu, Gu, Sun, Li, Yang, and Xiao]{su2024tablegpt2largemultimodal}
Su, A., Wang, A., Ye, C., Zhou, C., Zhang, G., Chen, G., Zhu, G., Wang, H., Xu, H., Chen, H., Li, H., Lan, H., Tian, J., Yuan, J., Zhao, J., Zhou, J., Shou, K., Zha, L., Long, L., Li, L., Wu, P., Zhang, Q., Huang, Q., Yang, S., Zhang, T., Ye, W., Zhu, W., Hu, X., Gu, X., Sun, X., Li, X., Yang, Y., and Xiao, Z.
\newblock {TableGPT2: A Large Multimodal Model with Tabular Data Integration}.
\newblock arXiv preprint arXiv:2411.02059, 2024.
\newblock URL \url{https://arxiv.org/abs/2411.02059}.

\bibitem[Sun et~al.(2025)Sun, Lu, Ling, Liu, Yao, Yang, and Chen]{sun2025scalinglonghorizonllmagent}
Sun, W., Lu, M., Ling, Z., Liu, K., Yao, X., Yang, Y., and Chen, J.
\newblock {Scaling Long-Horizon LLM Agent via Context-Folding}.
\newblock arXiv preprint arXiv:2510.11967, 2025.
\newblock URL \url{https://arxiv.org/abs/2510.11967}.

\bibitem[Tan et~al.(2024)Tan, Li, Patil, Wu, Zhang, Keutzer, Gonzalez, and Popa]{tan2024lloco}
Tan, S., Li, X., Patil, S., Wu, Z., Zhang, T., Keutzer, K., Gonzalez, J.~E., and Popa, R.~A.
\newblock {LLoCO: Learning Long Contexts Offline}.
\newblock In \emph{Proceedings of the 2024 Conference on Empirical Methods in Natural Language Processing (EMNLP)}, 2024.
\newblock URL \url{https://arxiv.org/abs/2404.07979}.

\bibitem[Xu et~al.(2025)Xu, Guo, He, Hu, He, Bai, Chen, Wang, Fan, Dang, Zhang, Wang, Chu, and Lin]{xu2025qwen25omnitechnicalreport}
Xu, J., Guo, Z., He, J., Hu, H., He, T., Bai, S., Chen, K., Wang, J., Fan, Y., Dang, K., Zhang, B., Wang, X., Chu, Y., and Lin, J.
\newblock {Qwen2.5-Omni Technical Report}.
\newblock arXiv preprint arXiv:2503.20215, 2025.
\newblock URL \url{https://arxiv.org/abs/2503.20215}.

\bibitem[Xu et~al.(2024)Xu, Wang, Wang, Chen, Pang, and Lin]{xu2024pointllmempoweringlarge}
Xu, R., Wang, X., Wang, T., Chen, Y., Pang, J., and Lin, D.
\newblock {PointLLM: Empowering Large Language Models to Understand Point Clouds}.
\newblock In \emph{European Conference on Computer Vision (ECCV)}, 2024.
\newblock URL \url{https://arxiv.org/abs/2308.16911}.

\bibitem[Yang et~al.(2025{\natexlab{a}})Yang, Li, Yang, Zhang, Hui, Zheng, Yu, Gao, Huang, Lv, Zheng, Liu, Zhou, Huang, Hu, Ge, Wei, Lin, Tang, Yang, Tu, Zhang, Yang, Yang, Zhou, Zhou, Lin, Dang, Bao, Yang, Yu, Deng, Li, Xue, Li, Zhang, Wang, Zhu, Men, Gao, Liu, Luo, Li, Tang, Yin, Ren, Wang, Zhang, Ren, Fan, Su, Zhang, Zhang, Wan, Liu, Wang, Cui, Zhang, Zhou, and Qiu]{qwen3technicalreport}
Yang, A., Li, A., Yang, B., Zhang, B., Hui, B., Zheng, B., Yu, B., Gao, C., Huang, C., Lv, C., Zheng, C., Liu, D., Zhou, F., Huang, F., Hu, F., Ge, H., Wei, H., Lin, H., Tang, J., Yang, J., Tu, J., Zhang, J., Yang, J., Yang, J., Zhou, J., Zhou, J., Lin, J., Dang, K., Bao, K., Yang, K., Yu, L., Deng, L., Li, M., Xue, M., Li, M., Zhang, P., Wang, P., Zhu, Q., Men, R., Gao, R., Liu, S., Luo, S., Li, T., Tang, T., Yin, W., Ren, X., Wang, X., Zhang, X., Ren, X., Fan, Y., Su, Y., Zhang, Y., Zhang, Y., Wan, Y., Liu, Y., Wang, Z., Cui, Z., Zhang, Z., Zhou, Z., and Qiu, Z.
\newblock {Qwen3 Technical Report}.
\newblock arXiv preprint arXiv:2505.09388, 2025{\natexlab{a}}.
\newblock URL \url{https://arxiv.org/abs/2505.09388}.

\bibitem[Yang et~al.(2025{\natexlab{b}})Yang, Lieret, Jimenez, Wettig, Khandpur, Zhang, Hui, Press, Schmidt, and Yang]{yang2025swesmithscalingdatasoftware}
Yang, J., Lieret, K., Jimenez, C.~E., Wettig, A., Khandpur, K., Zhang, Y., Hui, B., Press, O., Schmidt, L., and Yang, D.
\newblock {SWE-smith: Scaling Data for Software Engineering Agents}.
\newblock In \emph{Advances in Neural Information Processing Systems (NeurIPS), Datasets and Benchmarks Track}, 2025{\natexlab{b}}.
\newblock URL \url{https://arxiv.org/abs/2504.21798}.

\bibitem[Yang et~al.(2018)Yang, Qi, Zhang, Bengio, Cohen, Salakhutdinov, and Manning]{yang2018hotpotqadatasetdiverseexplainable}
Yang, Z., Qi, P., Zhang, S., Bengio, Y., Cohen, W.~W., Salakhutdinov, R., and Manning, C.~D.
\newblock {HotpotQA: A Dataset for Diverse, Explainable Multi-hop Question Answering}.
\newblock In \emph{Proceedings of the 2018 Conference on Empirical Methods in Natural Language Processing (EMNLP)}, pp.\  2369--2380, 2018.
\newblock URL \url{https://arxiv.org/abs/1809.09600}.

\bibitem[Ye et~al.(2025)Ye, Zhang, Li, Yin, Tao, Zhao, Su, Zhang, Qiao, Wang, Xie, Huang, Chen, Zhou, and Jiang]{ye2025agentfoldlonghorizonwebagents}
Ye, R., Zhang, Z., Li, K., Yin, H., Tao, Z., Zhao, Y., Su, L., Zhang, L., Qiao, Z., Wang, X., Xie, P., Huang, F., Chen, S., Zhou, J., and Jiang, Y.
\newblock {AgentFold: Long-Horizon Web Agents with Proactive Context Management}.
\newblock arXiv preprint arXiv:2510.24699, 2025.
\newblock URL \url{https://arxiv.org/abs/2510.24699}.

\bibitem[Yen et~al.(2024)Yen, Gao, and Chen]{yen2024longcontextlanguagemodelingparallel}
Yen, H., Gao, T., and Chen, D.
\newblock {Long-Context Language Modeling with Parallel Context Encoding}.
\newblock In \emph{Proceedings of the 62nd Annual Meeting of the Association for Computational Linguistics (ACL)}, 2024.
\newblock URL \url{https://arxiv.org/abs/2402.16617}.

\bibitem[Yuan et~al.(2023)Yuan, Yuan, Li, Dong, Lu, Tan, Zhou, and Zhou]{yuan2023scalingrelationshiplearningmathematical}
Yuan, Z., Yuan, H., Li, C., Dong, G., Lu, K., Tan, C., Zhou, C., and Zhou, J.
\newblock {Scaling Relationship on Learning Mathematical Reasoning with Large Language Models}.
\newblock arXiv preprint arXiv:2308.01825, 2023.
\newblock URL \url{https://arxiv.org/abs/2308.01825}.

\bibitem[Zelikman et~al.(2022)Zelikman, Wu, Mu, and Goodman]{zelikman2022starbootstrappingreasoningreasoning}
Zelikman, E., Wu, Y., Mu, J., and Goodman, N.~D.
\newblock {STaR: Bootstrapping Reasoning With Reasoning}.
\newblock In \emph{Advances in Neural Information Processing Systems (NeurIPS)}, 2022.
\newblock URL \url{https://arxiv.org/abs/2203.14465}.

\bibitem[Zhang et~al.(2025{\natexlab{a}})Zhang, Hu, Lu, Lange, and Clune]{zhang2025darwingodelmachineopenended}
Zhang, J., Hu, S., Lu, C., Lange, R., and Clune, J.
\newblock {Darwin G{\"o}del Machine: Open-Ended Evolution of Self-Improving Agents}.
\newblock arXiv preprint arXiv:2505.22954, 2025{\natexlab{a}}.
\newblock URL \url{https://arxiv.org/abs/2505.22954}.

\bibitem[Zhang et~al.(2025{\natexlab{b}})Zhang, Xiang, Yu, Teng, Chen, Chen, Zhuge, Cheng, Hong, Wang, Zheng, Liu, Luo, and Wu]{zhang2024aflowautomatingagenticworkflow}
Zhang, J., Xiang, J., Yu, Z., Teng, F., Chen, X., Chen, J., Zhuge, M., Cheng, X., Hong, S., Wang, J., Zheng, B., Liu, B., Luo, Y., and Wu, C.
\newblock {AFlow: Automating Agentic Workflow Generation}.
\newblock In \emph{International Conference on Learning Representations (ICLR)}, 2025{\natexlab{b}}.
\newblock URL \url{https://arxiv.org/abs/2410.10762}.

\bibitem[Zhang et~al.(2025{\natexlab{c}})Zhang, Hosseini, Bansal, Kazemi, Kumar, and Agarwal]{zhang2025generativeverifiers}
Zhang, L., Hosseini, A., Bansal, H., Kazemi, M., Kumar, A., and Agarwal, R.
\newblock {Generative Verifiers: Reward Modeling as Next-Token Prediction}.
\newblock In \emph{The Thirteenth International Conference on Learning Representations}, 2025{\natexlab{c}}.
\newblock URL \url{https://arxiv.org/abs/2408.15240}.

\bibitem[Zhang et~al.(2025{\natexlab{d}})Zhang, Liu, Xiao, Shao, Ye, and Dou]{zhang2024longcontextcompressionactivation}
Zhang, P., Liu, Z., Xiao, S., Shao, N., Ye, Q., and Dou, Z.
\newblock {Long Context Compression with Activation Beacon}.
\newblock In \emph{International Conference on Learning Representations (ICLR)}, 2025{\natexlab{d}}.
\newblock URL \url{https://arxiv.org/abs/2401.03462}.

\bibitem[Zhang et~al.(2023)Zhang, Sheng, Zhou, Chen, Zheng, Cai, Song, Tian, R{\'e}, Barrett, Wang, and Chen]{zhang2023h2oheavyhitteroracle}
Zhang, Z., Sheng, Y., Zhou, T., Chen, T., Zheng, L., Cai, R., Song, Z., Tian, Y., R{\'e}, C., Barrett, C., Wang, Z., and Chen, B.
\newblock {{H$_2$O}: Heavy-Hitter Oracle for Efficient Generative Inference of Large Language Models}.
\newblock In \emph{Advances in Neural Information Processing Systems (NeurIPS)}, 2023.
\newblock URL \url{https://arxiv.org/abs/2306.14048}.

\bibitem[Zheng et~al.(2023)Zheng, Chiang, Sheng, Zhuang, Wu, Zhuang, Lin, Li, Li, Xing, Zhang, Gonzalez, and Stoica]{zheng2023judgingllmasajudge}
Zheng, L., Chiang, W.-L., Sheng, Y., Zhuang, S., Wu, Z., Zhuang, Y., Lin, Z., Li, Z., Li, D., Xing, E.~P., Zhang, H., Gonzalez, J.~E., and Stoica, I.
\newblock {Judging LLM-as-a-Judge with MT-Bench and Chatbot Arena}.
\newblock In \emph{Advances in Neural Information Processing Systems (Datasets and Benchmarks Track)}, 2023.
\newblock URL \url{https://arxiv.org/abs/2306.05685}.

\bibitem[Zheng et~al.(2025)Zheng, Zhao, Li, Xie, Gao, Zhang, and Zhang]{zheng2025thoughtcommunicationmultiagentcollaboration}
Zheng, Y., Zhao, Z., Li, Z., Xie, Y., Gao, M., Zhang, L., and Zhang, K.
\newblock {Thought Communication in Multiagent Collaboration}.
\newblock In \emph{Advances in Neural Information Processing Systems (NeurIPS)}, 2025.
\newblock URL \url{https://arxiv.org/abs/2510.20733}.

\bibitem[Zhou et~al.(2025)Zhou, Qu, Wu, Kim, Prakash, Rus, Zhao, Low, and Liang]{zhou2025mem1learningsynergizememory}
Zhou, Z., Qu, A., Wu, Z., Kim, S., Prakash, A., Rus, D., Zhao, J., Low, B. K.~H., and Liang, P.~P.
\newblock {MEM1: Learning to Synergize Memory and Reasoning for Efficient Long-Horizon Agents}.
\newblock arXiv preprint arXiv:2506.15841, 2025.
\newblock URL \url{https://arxiv.org/abs/2506.15841}.

\bibitem[Zou et~al.(2026)Zou, Qiu, Li, Yang, Tieu, Lu, Shen, Tong, Choi, He, Zou, Wang, and Yang]{zou2026latentcollaborationmultiagentsystems}
Zou, J., Qiu, R., Li, G., Yang, X., Tieu, K., Lu, P., Shen, K., Tong, H., Choi, Y., He, J., Zou, J., Wang, M., and Yang, L.
\newblock {Latent Collaboration in Multi-Agent Systems}.
\newblock In \emph{Proceedings of the 43rd International Conference on Machine Learning (ICML)}, 2026.
\newblock URL \url{https://arxiv.org/abs/2511.20639}.

\bibitem[Zweiger et~al.(2026)Zweiger, Fu, Guo, and Kim]{zweiger2026fastkvcompactionattention}
Zweiger, A., Fu, X., Guo, H., and Kim, Y.
\newblock {Fast KV Compaction via Attention Matching}.
\newblock arXiv preprint arXiv:2602.16284, 2026.
\newblock URL \url{https://arxiv.org/abs/2602.16284}.

\end{thebibliography}
\bibliographystyle{mlsys2025}

\section*{AI Usage Disclosure}
\textbf{Ideation.} The core idea of expanding the harness/model co-design interface is entirely our own. AI agents based on GPT-5.5 and Claude Opus 4.8 helped refine and contextualize it within existing work.

\textbf{Code Generation.} Throughout development, we have used several frontier models based on the best available one at a given time and on subscription rate limits: GPT-5.5, Claude Opus 4.8, Claude Fable 5, GPT 5.6 Sol, GPT-6 Astra, Claude Fable 5.1 and Claude Opus 5.5. While we wrote the initial code's architecture and interfaces by hand (e.g., the main classes, the function signatures, the different modules and the file hierarchy), the implementation from that point onwards was entirely AI-generated.

\textbf{Experiment Design.} As with the code, we determined the experiments to run, but all hyperparameter search was performed by AI agents based on GPT-6 Astra, Claude Fable 5.1, and Claude Opus 5.5. The training durations required for convergence were also determined by these models.

\textbf{Data Generation.} Training data for self-study and rejection sampling were generated by the open models mentioned in the evaluation section.

\textbf{Writing and Literature Search.} We manually wrote a first draft, then we used Claude Opus 5.5 to perform edits and improvements. Where the model made non-trivial additions, we have carefully vetted and manually re-edited the whole paper to convey our ideas in our writing style. We have also used GPT-6 Astra and Gemini 4 Argon to review and improve the final draft from suggestions. For the related work, the model (Claude Opus 5.5) did expand upon our initial readings, but we have vetted this expansion. The precise set of hyperparameters was compiled by models from their memory files and experiment logs, which we have reviewed.

The authors take full responsibility for the content of the paper.

\onecolumn
\appendix
\section{Hyperparameters}
\label{app:hyperparameters}
The tables below list the hyperparameters of each experiment in the paper. We specified the AC interface, write modes, desired models, training and testing datasets and the high-level training phases (reconstruction, then task training), then tasked autonomous coding agents based on Claude Fable 5.1, Claude Opus 5.5 or GPT-6 Astra with finding the right hyperparameters and phase lengths rather than relying on manual or algorithmic search. Trained baselines, such as the text + reader LoRA of Section 3.5, were trained by the same agents tasked with optimizing parameters to produce fair baselines. The agents used shared memory files (harness-agnostic so that Claude and GPT models can share them) to preserve training insights across runs instead of rediscovering them each time.

As an example of beneficial automated search, consider the 0.6B Input Embeddings encoder of Section 3.5. An agent determined that initializing the projection from the encoder's width into the reader's with a least-squares map instead of a random one would unstall its training, allowing it to exceed the untuned reader on text. Such structural changes lie outside the search space of a standard hyperparameter search. Because the recipes were developed iteratively, the hyperparameters shown correspond to the final runs of each workload. Hardware is as described in Section 3. 

Shared across all experiments, unless a table says otherwise: AdamW with $\beta = (0.9, 0.95)$, $\epsilon = 10^{-8}$, weight decay 0 and one gradient-norm clip of 1.0 over the trained parameters (the encoder, and the reader adapter when it trains); a linear warm-up followed by the stated schedule, whose cosine decays to $0.1\times$ the base learning rate; LoRA adapters on the q, k, v, o projections of every full-attention block and the gate, up, down projections of every block, with $\alpha = 2r$; where a table lists the no-context penalty (Section~2.4), it applies only while the reader adapter trains, to each example with probability 0.25, scaled by $1/0.25$; thinking disabled except for the compaction agent and its summaries, the multi-agent solvers, and textual synthesis. One update is one optimizer step over the stated number of examples.

\hptable{Retrieval Q/A (Section 3.1).}{tab:hp-retrieval}{%
Reader / encoder & Qwen3.5-9B, frozen / Qwen3.5-2B with a LoRA adapter ($r = 128$). \\
Write mode & Input Embeddings plus Hidden Residuals at every fourth reader layer. \\
Compression & 0.1; the top $k$ results are encoded as $k/20$ calls of 20 passages, question first. \\
\midrule
Reconstruction & FineWeb-Edu passages reproduced from their ACs: 2,000 updates. \\
Task training & KL distillation toward the frozen 9B reading only the two gold passages as text. Stage 1: 5,600 updates on the BM25 top 20 with the gold passages injected. Stage 2: 2,400 updates on the top 100 or 200. \\
Optimization & 8 examples per update; encoder learning rate $5\times10^{-5}$; 50 warm-up updates, cosine, per phase. \\
\midrule
Evaluation & The 1,000 test questions; greedy, at most 1,024 new tokens; the answer is the reply's last ``Final answer:'' line, correct when it contains a gold answer after normalization. \\
Retrieval & BM25 (\texttt{bm25s}) over the 509,315 paragraphs of HotpotQA, querying with the question alone. \\
Ideal recall & A gold document that BM25 missed replaces a non-gold result at a random position. \\
Select $\rightarrow$ text & The untuned Qwen3.5-2B picks at most 2 of every 20 passages (greedy); the 9B reads the picks as text. \\
}

\hptable{Corpus compression on LongHealth (Section 3.2).}{tab:hp-corpus}{%
Model & Qwen3-4B-Instruct-2507, frozen (no reader adapter is trained). \\
Corpus & LongHealth patients 1--20, grouped into 4 contexts of 5 patients; 400 questions. \\
AC & Encoder-free All-Layer KVs at 0.1 of the context's KV entries. Initialized with Attention Matching's non-uniform fit (highest-attention keys, NNLS biases, least-squares values; self-study queries, at most 50,000 query vectors per KV head; per-KV-head budgets of at most 0.75). Keys, biases and values are then trained. \\
\midrule
Loss & KL toward the same model reading only the record of the question's patient (top-32 log-probabilities plus the remaining mass). \\
Training data & 17,764 synthetic question--answer pairs (self-study and multiple-choice questions), written and answered by Qwen3-4B-Instruct-2507 reading one patient's record; about 519 tokens per pair. \\
Optimization & Learning rate $10^{-3}$, 25 warm-up updates, cosine, no gradient clipping; 8 pairs per update; 2,221 updates (one epoch); seed 0. One update adds about 1,037 training tokens per context. \\
\midrule
Evaluation & The 400 questions with Attention Matching's prompt and answer parser; temperature 0.7, top-$p$ 0.8, top-$k$ 20, at most 2,048 new tokens; one pass per point. \\
Baselines & Long-context and gold-context references and AM Non-Uniform from Attention Matching's code (one pass each). Cartridges: as reported by Attention Matching at the same size. \\
}

\hptable{Agent trajectory compaction (Section 3.3).}{tab:hp-compaction}{%
Tasks & LCA Bug Localization (Python, Java, Kotlin), split by repository. The 200 test tasks are the first evaluation tasks whose original run ended within 20k--50k tokens. \\
Agent & Qwen3.5-9B, frozen, thinking on; temperature 1.0, top-$p$ 0.95, top-$k$ 20, presence penalty 1.5; at most 8,192 tokens per turn and 150 turns. \\
Prefix & Cut at the first step boundary at or after 20k tokens (mean 20.7k). \\
AC & Qwen3.5-2B encoder with a LoRA adapter ($r = 128$); Hidden Residuals; the prefix becomes 2,000 rows ($10\times$). \\
\midrule
Reconstruction & FineWeb-Edu reconstruction (2,000 updates, shared with Section 3.1), then reconstruction of agent-run prefixes (241 updates). \\
Stage 1 & KL toward the frozen 9B reading the full prefix, on the original run's continuation, with prefixes cut at 16k, 20k and 24k tokens: 1,504 updates. \\
Stage 2 & Cross-entropy on the shortest correct continuations of 20k prefixes: 545 updates. \\
Optimization & 8 examples per update; encoder learning rate $5\times10^{-5}$; 50 warm-up updates, cosine, per phase. \\
\midrule
Evaluation & Continuation budget of 50,000 tokens; a task is solved when the submitted file is among the files the fix changed; 3 runs per task. Difficulty: the original run's tokens after the cut. \\
Text compaction & The same 9B writes the summary through the harness's compaction tool. \\
Compaction time & One run at a time on one RTX PRO 6000: 30 summaries (6.16\,s mean) and AC encodes after a warm-up (1.09\,s mean). \\
}

\hptable{Multi-agent synthesis on DeepMath-103K (Section 3.4).}{tab:hp-multiagent}{%
Data & DeepMath-103K problems of difficulty $\geq 7$, split at random within each difficulty band: 50\% test, 15\% dev, 35\% train. We evaluate every Mixed test problem plus 300 each with $k = 0$ and $k = 3$ (1,709 after removing inputs over 72k tokens; 286 / 376 / 748 / 299 at $k = 0 / 1 / 2 / 3$). \\
Solvers & 3 runs of Qwen3.5-9B with shell and Python tools, thinking on; temperature 1.0, top-$p$ 0.95, top-$k$ 20, presence penalty 1.5; at most 8,192 tokens per turn, 100 turns and 40k tokens per run. \\
AC & Qwen3.5-2B encoder with a LoRA adapter ($r = 128$); the 9B reader stays frozen. Input Embeddings plus Hidden Residuals at every fourth reader layer; each run is encoded alone at 0.1. \\
\midrule
Reconstruction & FineWeb-Edu reconstruction (2,000 updates), then reconstruction of solver runs (560 updates). \\
Reading step & Up to 2 fixed questions per training run, from 8 templates (e.g., what the run concluded in turn $j$, or how much to trust its final answer); KL toward the frozen 9B reading the run as text: 829 updates of 24. \\
Picking step & Training problems with $k \in \{1, 2\}$, in all 6 orderings; target ``Correct agent: $N$'': 292 updates of 24. \\
Optimization & Encoder learning rate $5\times10^{-5}$; 50 warm-up updates, cosine; checkpoints chosen on dev. \\
\midrule
Textual synthesis & The frozen 9B, thinking on, reads the 3 runs (full runs, results with summaries, or results only) and gives one answer; sampling as for the solvers, at most 64,000 new tokens; 5 samples, averaged. \\
Textual pick & The frozen 9B reads the 3 full runs as text with the AC picker's instruction and outputs a label. \\
Reference & The picking step on full runs as text, training a reader LoRA ($r = 128$, learning rate $2\times10^{-5}$). \\
Evaluation & Answers checked with \texttt{math-verify}; picks averaged over the 6 orderings; majority-vote ties split evenly. \\
Speed & 30 dev problems, one request at a time on one RTX PRO 6000; mean seconds per decision. \\
}

\hptable{Training and ablations on controlled HotpotQA (Section 3.5).}{tab:hp-ablations}{%
Reader & Qwen3-4B-Instruct-2507 with a LoRA adapter ($r = 128$); learning rate 0 for the frozen-reader arms. \\
Encoder & The reader's base with its own LoRA adapter ($r = 128$). Encoder-size arms: Qwen3-0.6B or Qwen3-1.7B with a linear skip into the reader's width (learning rate $10^{-4}$). \\
Write modes & Input Embeddings; Hidden Residuals at every fourth reader layer; All-Layer KVs. \\
Compression & 0.1; the 20 passages are read in one encoder call, question first. \\
\midrule
Reconstruction & FineWeb-Edu reconstruction: 2,000 updates of 8. \\
Task training & Supervised fine-tuning on HotpotQA answers. Panels (a) and (c): 4,000 updates of 8. Panel (b): 11,200 updates of 8, one pass over about 90k questions; All-Layer KVs start from scratch. \\
Optimization & Learning rates $2\times10^{-5}$ unless stated above; 50 warm-up updates, cosine; no-context penalty $\lambda = 1.0$ when the reader trains. \\
Text + reader LoRA & The same reader with a LoRA adapter ($r = 128$) trained on the same questions as text, with the same schedule. \\
\midrule
Evaluation & BM25 top 20 with both gold documents injected; one greedy sample. Panels (a) and (c): 200 HotpotQA validation questions. Panel (b): 1,000 other validation questions, every 800 updates. \\
Time to first token & One request on one GPU. \\
}

\end{document}